\documentclass[10pt,twocolumn,letterpaper]{article}
\usepackage[pagenumbers]{cvpr}
\usepackage{microtype}

\renewcommand{\paragraph}[1]{\vspace{.5em}\noindent\textbf{#1}}

\usepackage{amsmath,amssymb,array}
\makeatletter
\@ifundefined{linenomath}{\newenvironment{linenomath}{}{}}{}
\makeatother
\newtheorem{proposition}{Proposition}
\AtBeginDocument{%
  \crefname{section}{Section}{Sections}%
  \Crefname{section}{Section}{Sections}%
  \crefname{subsection}{Section}{Sections}%
  \Crefname{subsection}{Section}{Sections}%
  \crefname{subsubsection}{Section}{Sections}%
  \Crefname{subsubsection}{Section}{Sections}%
  \crefname{figure}{Figure}{Figures}%
  \Crefname{figure}{Figure}{Figures}%
  \crefname{table}{Table}{Tables}%
  \Crefname{table}{Table}{Tables}%
  \crefname{equation}{Equation}{Equations}%
  \Crefname{equation}{Equation}{Equations}%
  \crefname{proposition}{Proposition}{Propositions}%
  \Crefname{proposition}{Proposition}{Propositions}%
}
\newcommand{\method}{CFG-DAgger}
\newcommand{\collection}{Rollback}
\definecolor{rollbackred}{RGB}{204,0,0}
\definecolor{rollbackgreen}{RGB}{0,123,56}
\definecolor{rollbackorange}{RGB}{148,111,0}
\definecolor{rollbackblue}{RGB}{0,123,168}

\definecolor{cvprblue}{rgb}{0.21,0.49,0.74}
\usepackage[pagebackref,breaklinks,colorlinks,allcolors=cvprblue]{hyperref}
\def\confName{CVPR}
\def\confYear{2027}
\title{CFG-DAgger: Learning from Corrections, Steering Away from Mistakes}
\author{Xi Zhang \quad Caicheng Wang \quad Ziyuan Qin \quad Shuo Li \quad Zipeng Ye \quad Jie Hu\\
Meituan}
\begin{document}
\maketitle
% !TeX root = ../main.tex
\begin{abstract}
Vision-language-action (VLA) flow policies fine-tuned by imitation drift into uncovered states. Interactive methods like HG-DAgger imitate expert corrections while discarding failed autonomous rollouts, whereas critic-based methods like RECAP retain failures at the cost of critic overhead and noisy advantage labels under high failure rates. We show that teleoperation-free failed rollouts yield nearly free gains when expert corrections are scarce. Our \collection{} protocol marks a pre-failure branch point on every failure to extract a local negative deviation, reserving teleoperated corrections for a chosen fraction. \method{} trains one critic-free conditional flow policy on demonstrations, corrections, and negative deviations, then applies classifier-free guidance at test time. Our analysis unifies negative and unconditional guidance under one posterior assumption, proves that unconditional guidance equals posterior-damped negative guidance in population velocity space, and shows that test-time headroom over the positive policy is governed by residual bad-mode mass at branch states. Across seven RoboTwin tasks at fixed guidance scale 2.0, failed rollouts alone (0\% teleoperation) lift \method{} by +7.50pp over SFT, mainly on early-error tasks. At 25\% teleoperation, expanding failures beyond 1:1 pairing raises mean success from 75.29\% to 78.14\%, beating HG-DAgger (71.79\%) and RECAP (70.14\%). At the 100\% teleoperation ceiling, residual bad-mode mass nearly vanishes and \method{} matches HG-DAgger (87.86\% vs.\ 87.29\%), where single-branch imitation suffices. On three physical dual-arm tasks (12.5\% teleoperation), \method{} mirrors this trend, reaching 66.7\% mean success vs.\ 53.3\% for HG-DAgger and 46.7\% for RECAP.
\end{abstract}

% !TeX root = ../main.tex
\section{Introduction}
\label{sec:intro}

\begin{figure*}[t]
  \centering
  \includegraphics[width=0.96\textwidth]{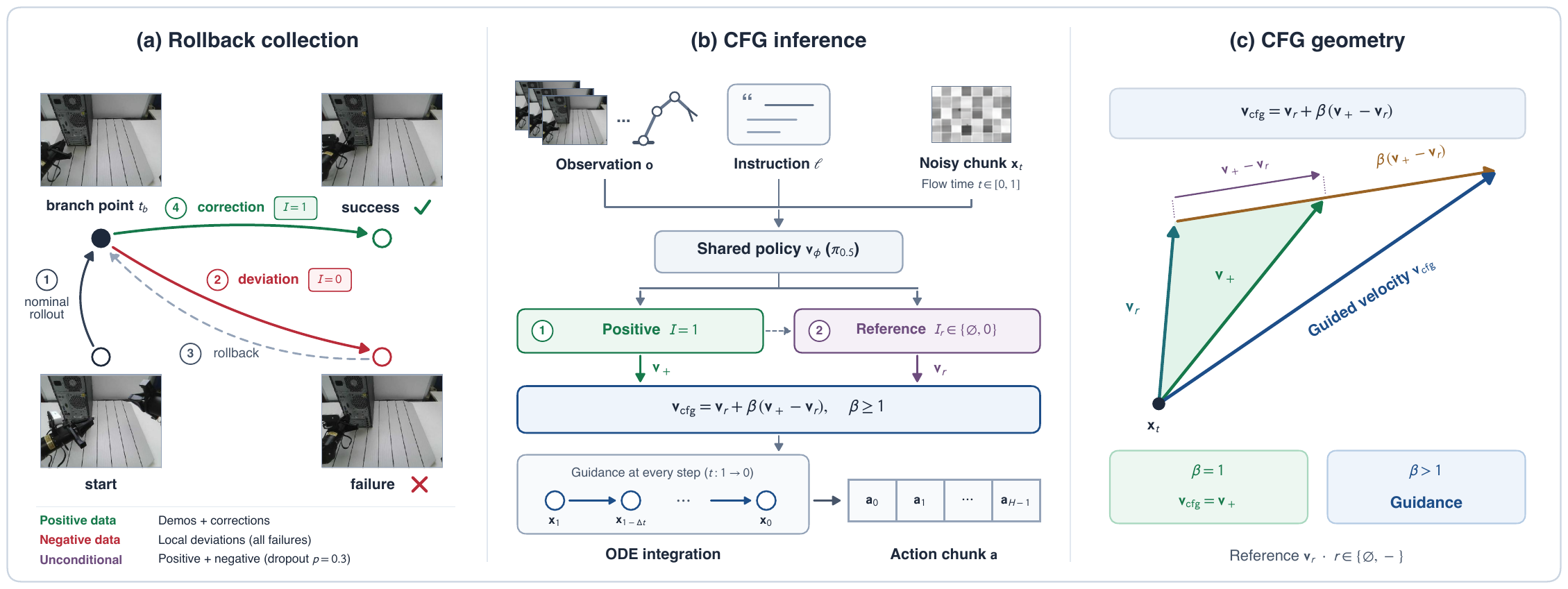}
  \caption{Overview of \collection{} data collection and \method{} post-training. (a) Chronological collection flow on a failing rollout: arrow~(1) (\emph{nominal rollout}) traces autonomous execution up to the pre-failure branch point $t_b$ (retained for full-trajectory baselines such as RECAP, and excluded from \method{} training). Arrow~(2) retains the local deviation ($I=0$) on every failed rollout, including autonomous evaluation failures collected without teleoperation. Arrows~(3)--(4) optionally roll back to $t_b$ and record an expert correction ($I=1$) on a fraction $p_{\mathrm{teleop}}$ of failures, while indicator dropout on positive and negative records trains the unconditional branch ($I=\varnothing$). (b) At each flow step, the shared policy predicts positive ($\mathbf v_+$) and reference ($\mathbf v_r$) velocities from identical inputs. (c) CFG combines $\mathbf v_+$ and $\mathbf v_r$ ($r\in\{\varnothing,-\}$) via $\mathbf v_{\mathrm{cfg}}=\mathbf v_r+\beta(\mathbf v_+-\mathbf v_r)$, recovering $\mathbf v_+$ at $\beta=1$.}
  \label{fig:overview}
\end{figure*}

Vision-language-action (VLA) flow policies trained on demonstrations acquire broad manipulation skills~\cite{black2025pi05}, yet autonomous deployment exposes out-of-distribution states where the policy fails. Interactive imitation learning mitigates this covariate shift through human corrections on learner-visited states~\cite{ross2011reduction,kelly2019hgdagger}. In routine robot development, deployment naturally mixes two kinds of experience: autonomous evaluation rollouts that produce abundant failed trajectories without human control, and interactive interventions where an operator takes over to demonstrate a correction. Standard human-in-the-loop (HIL) methods such as HG-DAgger~\cite{kelly2019hgdagger} imitate only teleoperated corrections while discarding all failed autonomous rollouts. Advantage-conditioned methods such as RECAP~\cite{amin2025pi06star} can ingest failed evaluation rollouts by fitting a value critic and thresholding estimated advantages, adding critic overhead and sensitivity to task failure rates.

Because marking failure onset on the spot requires far less effort than resetting and teleoperating a correction, negative failure supervision and expert teleoperation need not be collected at the same rate. We introduce \emph{\collection{}} (\Cref{fig:overview}) to combine teleoperation-free failed rollouts with optional teleoperated corrections. On every failing rollout, whether from autonomous evaluation or interactive deployment, marking a pre-failure branch point $t_b$ extracts a local negative deviation window. On a chosen fraction $p_{\mathrm{teleop}}$ of failures, the operator optionally rolls back to $t_b$ and teleoperates an expert correction. This spans zero teleoperation from failed rollouts alone ($p_{\mathrm{teleop}}=0\%$) to full 1:1 paired rollback ($p_{\mathrm{teleop}}=100\%$).

Building on this dataset, \emph{Classifier-Free Guidance for Dataset Aggregation} (\method{}) post-trains one shared conditional flow policy on demonstrations plus \collection{} corrections ($\mathcal D^+$) and local failure deviations ($\mathcal D^-$). Uniform indicator dropout (rate 0.3) induces an unconditional branch on the same weights. At deployment, classifier-free guidance (CFG)~\cite{ho2022classifierfree} with guidance scale $\beta\ge 1$ steers action generation from either the negative reference ($r=-$) or the unconditional reference ($r=\varnothing$) toward the positive prediction. This design combines $\beta=1$ negative-conditioned joint training with explicit test-time repulsion at $\beta>1$.

Our theory makes three points. First, both guidance references depend monotonically on the same positive-source posterior, unifying conditional policy improvement under one ordering assumption without requiring bounded density ratios. Second, at the population optimum in flow-matching velocity space, both references steer in the same direction, while unconditional guidance damps the effective scale where positive density dominates. Third, test-time headroom over the positive policy $\pi_+$ on covered branch states is governed by residual branch-point bad-mode mass $m(\pi_+)$, whose baseline proxy drops $\approx$90-fold from $0\%$ to $100\%$ teleoperation. With near-optimal good modes, headroom over $\pi_+$ nearly vanishes at $100\%$ teleoperation---where guidance counteracts shared-network leakage to match HG-DAgger---yet persists at $25\%$ on uncorrected branches where generalization seeds positive support. At $0\%$ teleoperation, closed-loop gains stem mainly from $\beta=1$ joint training outside the reweighting bound.

Our main contributions are:
\begin{itemize}
  \item \textbf{Mixing failed rollouts and optional \collection{} in \method{}:} We combine local deviations from teleoperation-free failed rollouts with optional \collection{} corrections into binary conditioning for one critic-free VLA flow policy.
  \item \textbf{Guidance theory and offline verification:} We unify policy improvement under one posterior assumption, prove population velocity equivalence between references, relate test-time headroom over $\pi_+$ to branch-point bad-mode mass $m(\pi_+)$, and verify these predictions across 28 checkpoints.
  \item \textbf{Simulated and physical validation:} Across seven RoboTwin tasks ($\beta=2.0$), teleoperation-free failures deliver strong mean gains under scarce corrections: \method{} beats SFT by +7.50pp at $0\%$ teleoperation (mainly on early-error tasks), raises mean success at $25\%$ when expanding failures beyond 1:1 pairing (75.29\% to 78.14\%, subject to failure-pool balance) to outperform HG-DAgger (71.79\%) and RECAP (70.14\%), and matches HG-DAgger at the $100\%$ teleoperation ceiling where single-branch imitation suffices. Three physical dual-arm tasks (12.5\% teleoperation) mirror this trend, reaching 66.7\% mean success vs.\ 53.3\% for HG-DAgger and 46.7\% for RECAP.
\end{itemize}

% !TeX root = ../main.tex
\section{Related work}
\label{sec:related}
\paragraph{Interactive imitation and rollback collection.}
Interactive imitation learning mitigates compounding errors by querying an expert at learner-visited states~\cite{ross2011reduction}, triggered by human oversight as in HG-DAgger~\cite{kelly2019hgdagger} or by policy uncertainty as in Diff-DAgger~\cite{lee2025diffdagger}. To use mixed rollouts more effectively, IWR reweights intervention transitions~\cite{mandlekar2020iwr}, Sirius downweights pre-intervention actions~\cite{liu2023sirius}, and CEILing combines corrective demonstrations with evaluative feedback~\cite{chisari2021ceiling}. Moving beyond forward-only takeovers, recent systems rewind execution before collecting corrections. Genie Centurion resets to human-selected waypoints~\cite{wang2025gcent}, and RaC learns explicit recovery behaviors~\cite{hu2025rac}. Hi-WM branches human corrections inside a learned world model~\cite{li2026hiwm}, while world-model Rollback derives quality labels from tree-search rollouts~\cite{luo2026wmrollback}. Unlike methods that discard pre-reset failures or require 1:1 expert teleoperation on every mistake, our Rollback protocol operates directly on simulated and physical rollouts. It extracts local negative deviations from all failed rollouts (including autonomous evaluations), reserves teleoperated corrections for an adjustable fraction $p_{\mathrm{teleop}}$, and excludes backward reset motions from training.

\paragraph{Learning from corrective and comparative feedback.}
Prior work converts corrective interventions into policy updates through architectural adapters, preference objectives, or conditional generation. Compliant Residual DAgger learns residual action adjustments~\cite{xu2025crdagger}, FlowDAgger steers a latent noise policy upstream of a frozen flow backbone~\cite{murray2026flowdagger}, and SDP supervises desired action sets~\cite{li2026sdp}. Preference-based approaches optimize pairwise rankings over trajectories or action chunks, including CPL~\cite{hejna2024cpl}, DeformPAM~\cite{chen2025deformpam}, and PHIL~\cite{jiang2026phil}. Closely related, FlowPRO combines rollback interventions with reference-relative preference optimization, proximal regularization, and synthesized counterfactual pairs, while also testing a binary-conditioned flow-matching baseline under positive-unconditional guidance~\cite{wu2026flowpro}. CFG-DAgger trains a single conditional flow policy directly on unaligned positive and negative segments without synthesizing counterfactual pairs, and isolates how negative-pool scale and guidance-reference choice interact across teleoperation budgets.

\paragraph{Conditional policy extraction and test-time guidance.}
Classifier-free guidance (CFG) steers generative sampling by contrasting conditional and reference velocity fields~\cite{ho2022classifierfree,lipman2022flow}. In reinforcement learning, CFGRL shows that guiding a conditional policy acts as a regularized policy-improvement operator when conditioning probabilities increase with action advantage~\cite{frans2025cfgrl}. RECAP scales advantage-conditioned extraction to large VLA flow models by training a value critic on full trajectories~\cite{amin2025pi06star,black2025pi05}, and TACO pairs a tactile world model with a value critic to label synthetic corrections for unconditional CFG~\cite{liu2026taco}. Complementary test-time steering methods rely on external critics or barrier functions during sampling. CCDP and REACH repel trajectories from failure regions~\cite{razmjoo2025ccdp,ke2026reach}, while Latent Policy Barrier restricts denoising to in-distribution manifolds~\cite{sun2025lpb}. QGF and PreferenceFlow inject critic or preference gradients into intermediate flow steps~\cite{zhou2026qgf,tang2026preferenceflow}, and CycleVLA ranks completed action chunks~\cite{ma2026cyclevla}. CFG-DAgger removes auxiliary value critics, world models, and test-time verifiers by reading binary conditioning labels directly from failed autonomous rollouts and optional Rollback interventions, and empirically compares negative and unconditional references under identical weights.

% !TeX root = ../main.tex
\section{Preliminaries}
\label{sec:background}

\paragraph{Reinforcement learning.}
For a fixed task, a policy $\pi(\mathbf a_t|\mathbf o_t)$ maps observation $\mathbf o_t\in\mathcal O$ to a distribution over actions $\mathbf a_t\in\mathcal A$, inducing trajectory distribution $p_\pi$ over horizon $T$. With bounded rewards $r_t=r(\mathbf o_t,\mathbf a_t)$ and discount $\gamma\in[0,1]$, expected discounted return is
\begin{equation}
J(\pi)=\mathbb E_{\tau\sim p_\pi}\!\left[\sum_{t=0}^{T-1}\gamma^t r_t\right].
\label{eq:rl-return}
\end{equation}
Folding the decision index into the state, $V^\pi(\mathbf o)$ and $Q^\pi(\mathbf o,\mathbf a)$ denote state and state-action values, and $A^\pi(\mathbf o,\mathbf a)=Q^\pi(\mathbf o,\mathbf a)-V^\pi(\mathbf o)$ is the advantage.

\paragraph{Conditional flow policies and guidance.}
A flow policy generates an action chunk $\mathbf a\in\mathbb R^{H\times d}$ by integrating a learned velocity field from Gaussian noise ($t=1$) to data ($t=0$) over flow time $t\in[0,1]$~\cite{lipman2022flow}. Following $\pi^{*}_{0.6}$~\cite{amin2025pi06star} and CFGRL~\cite{frans2025cfgrl}, we parameterize the shared velocity field as
\begin{equation}
\mathbf v_\phi(\mathbf x_t,t,\mathbf o,\ell,I).
\label{eq:flow-velocity}
\end{equation}
Here $\mathbf x_t$ is the intermediate chunk at flow time $t$, $\mathbf o$ contains multi-view images and proprioception, $\ell$ is the language instruction, and $I\in\{0,1,\varnothing\}$ is the condition indicator. At inference, classifier-free guidance (CFG) extrapolates from a reference velocity $\mathbf v_r$ with $r\in\{\varnothing,-\}$ (unconditional $\mathbf v_\varnothing$ for $I=\varnothing$, or negative $\mathbf v_-$ for $I=0$) toward the positive velocity $\mathbf v_+$ ($I=1$)~\cite{ho2022classifierfree,liu2022composable,ban2024negative}:
\begin{equation}
\mathbf v_{\mathrm{cfg}}
=\mathbf v_r+\beta(\mathbf v_+-\mathbf v_r),
\label{eq:cfg-guidance}
\end{equation}
with scale $\beta\ge1$. Setting $\beta=1$ recovers $\mathbf v_+$ in one forward pass.

\paragraph{Post-training on deployment data.}
HG-DAgger~\cite{kelly2019hgdagger} aggregates expert corrections with initial demonstrations while discarding all autonomous segments prior to takeover. RECAP~\cite{amin2025pi06star} retains failed autonomous rollouts by fitting a value critic $\widehat V(\mathbf o)$ across all trajectories and computing $N$-step temporal-difference advantages:
\begin{equation}
\widehat A_t^{(N)}=\sum_{k=0}^{N-1}r_{t+k}
+\widehat V(\mathbf o_{t+N})-\widehat V(\mathbf o_t).
\label{eq:recap-advantage}
\end{equation}
Thresholding $\widehat A_t^{(N)}$ assigns binary indicators ($I\in\{0,1\}$) to autonomous frames, whereas demonstrations and expert corrections receive $I=1$. Because outcome-based RECAP relies on sparse episode returns, credit assignment depends on critic accuracy and quantile calibration. \method{} extracts local positive and negative supervision directly from failed autonomous rollouts and optional Rollback interventions (\Cref{fig:data-usage}).

% !TeX root = ../main.tex
\section{CFG-DAgger}
\label{sec:method}

Failing rollouts carry two distinct signals: a local segment showing how the policy deviates into failure, and an optional expert correction from the same pre-failure state. In practice, routine autonomous evaluations already yield abundant failed rollouts without extra collection effort, whereas interactive Rollback teleoperation is applied optionally when operator time permits. \method{} combines both sources into one conditional flow policy without a value model.

\subsection{Rollback collection and mixing failed rollouts}
\label{sec:collection}
During autonomous deployment, the policy runs autonomously and exposes a pool of failure events. As illustrated chronologically in~\Cref{fig:overview}(a), each failing rollout contributes supervision as follows:
\begin{enumerate}[label=\arabic*),itemsep=1pt,topsep=2pt]
  \item \textbf{Autonomous execution to failure:} the policy executes a \emph{nominal rollout} prefix (arrow~(1) in~\Cref{fig:overview}(a)) before diverging into clear failure at $t_{\mathrm{end}}$. Full trajectories including this prefix are retained for full-trajectory baselines such as RECAP, whereas \method{} excludes the nominal prefix from policy training.
  \item \textbf{Failure-onset marking (all failures, including evaluations):} an operator marks a pre-failure branch point $t_b < t_{\mathrm{end}}$ on the spot and retains chunk start frames in $[t_b, \min(t_b+H, t_{\mathrm{end}}))$ ($H=50$, arrow~(2)) as a negative deviation $\tau_j^-$.
  \item \textbf{Optional Rollback teleoperation ($p_{\mathrm{teleop}}$):} on a fraction $p_{\mathrm{teleop}}\in[0,1]$ of failures, the robot rolls back to $t_b$ via simulator state reset or hardware reverse replay (arrow~(3)). The expert then demonstrates a correction (arrow~(4)).
\end{enumerate}

\begin{figure}[t]
  \centering
  \includegraphics[width=0.95\linewidth]{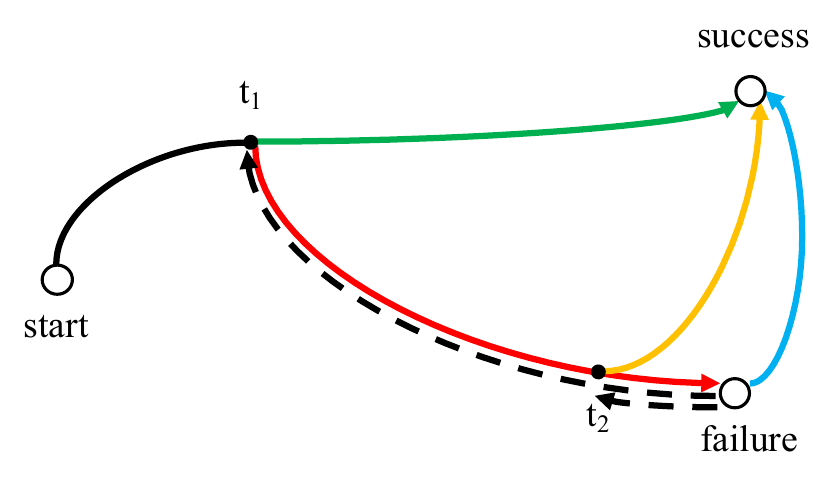}
  \caption{Flexible Rollback oversight across a failing rollout. Every failed rollout yields a local deviation window (\textcolor{rollbackred}{red}) starting from a marked branch point $t_b < t_{\mathrm{end}}$. On a fraction $p_{\mathrm{teleop}}$ of failures, the robot rolls back to $t_1$ (\textcolor{rollbackgreen}{green}) or $t_2$ (\textcolor{rollbackorange}{orange}) for an expert correction. Direct takeover (\textcolor{rollbackblue}{blue}) matches HG-DAgger.}
  \label{fig:rollback-hil}
\end{figure}

This flexible protocol mixes free evaluation failures with targeted teleoperation across a continuous budget. Setting $p_{\mathrm{teleop}}=0\%$ learns from failed rollouts alone with zero teleoperation, while $p_{\mathrm{teleop}}=25\%$ pairs one quarter of failures with corrections and keeps the rest as negative-only data. Full 1:1 Rollback corresponds to $p_{\mathrm{teleop}}=100\%$. As shown in~\Cref{fig:rollback-hil}, varying $t_b$ spans early rollback through direct takeover at $t_{\mathrm{end}}$ (HG-DAgger, where $\tau_j^-=\emptyset$), with no frame alignment required.

\subsection{Dataset aggregation and conditional learning}
\label{sec:labels}
\label{sec:learning}
\label{sec:guidance}
\method{} aggregates positive and negative training pools:
\begin{equation}
\mathcal D^+ = \mathcal D_{\mathrm{demo}}\cup\mathcal D_{\mathrm{corr}},
\qquad
\mathcal D^- = \bigcup_j\tau_j^-.
\label{eq:segment-pools}
\end{equation}
Positive chunks receive $I=1$ and negative chunks receive $I=0$. Nominal rollout prefixes preceding $t_b$ (arrow~(1) in~\Cref{fig:overview}(a)), successful autonomous rollouts, and backward reset motions are excluded from training (Supplementary~\Cref{app:data}). We post-train one shared conditional flow policy $\mathbf v_\phi$ on $\mathcal D^+\cup\mathcal D^-$ using the standard flow-matching velocity loss with uniform sampling and unit negative weight. Each labeled chunk independently drops its indicator to $I=\varnothing$ with probability $p=0.3$, training an unconditional branch on the same weights. At low budgets, joint training with negative windows already regularizes the $\beta=1$ branch, while CFG (\Cref{eq:cfg-guidance}) adds repulsion from the negative ($r=-$, primary) or unconditional ($r=\varnothing$) reference. Compared with RECAP, which processes failed evaluation rollouts through a learned value critic and advantage thresholds, \method{} uses a typically seconds-level branch mark $t_b$ for direct local credit assignment with zero critic training or threshold tuning.

\subsection{Conditional policy improvement and guidance analysis}
\label{sec:local-theory}
Training on positive and negative pools ($\mathcal D^+$ and $\mathcal D^-$) simplifies CFG policy improvement and yields an exact population flow-matching relation between both references.

\paragraph{Conditional mixture and unified posterior.}
Fix a task and identify $\mathbf o$ with the Markov state (folding in the decision index). Let $p_+(\mathbf a|\mathbf o)$ and $p_-(\mathbf a|\mathbf o)$ be the population densities of $\mathcal D^+$ and $\mathcal D^-$ under training weights. On branch states where both pools have support, let $\rho(\mathbf o)\in(0,1)$ denote the state-dependent positive share. At non-branch states ($\rho(\mathbf o)=1$), $p_\varnothing=p_+$ automatically preserves $\widetilde\pi_{\beta,\varnothing}=\pi_+$, and our idealized analysis likewise sets $\widetilde\pi_{\beta,-}=\pi_+$ there (whereas deployed constant-$\beta$ negative guidance relies on neural generalization). Under uniform dropout $p\in(0,1)$, $p$ cancels identically and the unconditional target becomes
\begin{equation}
p_\varnothing(\mathbf a|\mathbf o) = \rho(\mathbf o)\,p_+(\mathbf a|\mathbf o) + (1-\rho(\mathbf o))\,p_-(\mathbf a|\mathbf o).
\label{eq:method-unconditional-mixture}
\end{equation}
Conditioning on pre-dropout labeled membership ($I\neq\varnothing$), let $\eta(\mathbf a,\mathbf o)=\mathbb P(I=1\mid \mathbf a,\mathbf o,I\neq\varnothing)$ be the positive-source posterior. Bayes' rule expresses both density ratios as monotone functions of the same posterior $\eta$:
\begin{equation}
\begin{aligned}
\frac{p_+(\mathbf a|\mathbf o)}{p_-(\mathbf a|\mathbf o)}
&=\frac{1-\rho(\mathbf o)}{\rho(\mathbf o)}\frac{\eta(\mathbf a,\mathbf o)}{1-\eta(\mathbf a,\mathbf o)},\\
\frac{p_+(\mathbf a|\mathbf o)}{p_\varnothing(\mathbf a|\mathbf o)}
&=\frac{\eta(\mathbf a,\mathbf o)}{\rho(\mathbf o)}\le\frac{1}{\rho(\mathbf o)}.
\end{aligned}
\label{eq:label-ratios}
\end{equation}
For $r\in\{\varnothing,-\}$ and $\beta\ge1$, define the idealized reweighted policy relative to $\pi_+=p_+$ as
\begin{equation}
\begin{aligned}
\widetilde\pi_{\beta,r}(\mathbf a|\mathbf o)
&\propto p_+(\mathbf a|\mathbf o)\,w_r(\mathbf a,\mathbf o),\\
w_r(\mathbf a,\mathbf o)
&=\left[\frac{p_+(\mathbf a|\mathbf o)}{p_r(\mathbf a|\mathbf o)}\right]^{\beta-1},
\end{aligned}
\label{eq:method-reweighting}
\end{equation}
with normalizer $Z_r(\mathbf o)=\mathbb E_{\mathbf a\sim\pi_+}[w_r(\mathbf a,\mathbf o)]$.

\begin{proposition}[Conditional policy improvement]
\label{prop:guidance-improvement}
Consider a finite-horizon MDP with bounded rewards, discount $\gamma\in[0,1]$, $\pi_+=p_+$, and advantage $A^+=A^{\pi_+}$. Fix $\beta\ge1$ and $r\in\{\varnothing,-\}$, and assume $\rho(\mathbf o)>0$ on all reachable states (excluding states without positive data). At every branch state with $\rho(\mathbf o)\in(0,1)$, suppose $\eta(\mathbf a,\mathbf o)=g_{\mathbf o}(A^+(\mathbf o,\mathbf a))$ $\pi_+(\cdot|\mathbf o)$-a.e.\ for a nondecreasing $g_{\mathbf o}:\mathbb R\to(0,1)$ with $Z_r(\mathbf o)<\infty$, while non-branch states ($\rho(\mathbf o)=1$) set $\widetilde\pi_{\beta,r}(\cdot|\mathbf o)=\pi_+(\cdot|\mathbf o)$. Then
\begin{equation}
\begin{aligned}
\mathbb E_{\widetilde\pi_{\beta,r}}[A^+(\mathbf o,\cdot)]
&=\frac{\operatorname{Cov}_{\pi_+}(A^+, w_r(A^+))}{\mathbb E_{\pi_+}[w_r(A^+)]}\ge 0,\\
J(\widetilde\pi_{\beta,r})&\ge J(\pi_+).
\end{aligned}
\label{eq:method-improvement}
\end{equation}
Whenever $Z_-(\mathbf o)<\infty$, the negative reference also satisfies $\mathbb E_{\widetilde\pi_{\beta,-}}[A^+(\mathbf o,\cdot)]\ge\mathbb E_{\widetilde\pi_{\beta,\varnothing}}[A^+(\mathbf o,\cdot)]\ge 0$.
\end{proposition}

\Cref{prop:guidance-improvement} adapts CFGRL's monotone-reweighting proof~\cite{frans2025cfgrl} to positive and negative pools (Supplementary~\Cref{app:recap-derivation}). For $r=\varnothing$, $Z_\varnothing(\mathbf o)\le \rho(\mathbf o)^{-(\beta-1)}<\infty$ holds automatically, whereas $r=-$ requires support overlap ($p_+\ll p_-$) and finite $Z_-(\mathbf o)$ without bounded ratios. The per-state advantage ordering between $r=-$ and $r=\varnothing$ does not imply $J$-ordering because $d^{\widetilde\pi}$ depends on $r$.

\paragraph{Population flow-matching velocity equivalence.}
On branch states ($\rho(\mathbf o)\in(0,1)$) at the population optimum, this conditional mixture yields an exact velocity-space identity between both references. For any shared conditional path $p_t(\mathbf x_t|\mathbf a)$, $p_t^\varnothing=\rho(\mathbf o)p_t^+ + (1-\rho(\mathbf o))p_t^-$ gives $\mathbf v_\varnothing(\mathbf x_t,t|\mathbf o)=\eta_t\mathbf v_+ + (1-\eta_t)\mathbf v_-$ by Bayes' rule, where $\eta_t=\mathbb P(I=1\mid \mathbf x_t,t,\mathbf o,I\neq\varnothing)\in[0,1]$. Subtracting from $\mathbf v_+$ yields
\begin{equation}
\begin{aligned}
\mathbf v_+ - \mathbf v_\varnothing &= (1-\eta_t)(\mathbf v_+ - \mathbf v_-),\\
\mathbf v_{\mathrm{cfg}}^\varnothing(\beta) &= \mathbf v_{\mathrm{cfg}}^-\!\bigl(\beta_{\mathrm{eff}}\bigr),\\
\beta_{\mathrm{eff}} &= 1+(\beta-1)(1-\eta_t)\in[1,\beta].
\end{aligned}
\label{eq:velocity-equivalence}
\end{equation}
Both references steer in the exact same direction $\mathbf v_+-\mathbf v_-$. Unconditional guidance acts as posterior-damped negative guidance whose effective scale shrinks toward $1$ where positive density dominates ($\eta_t\to 1$).

\paragraph{When guidance helps and when it vanishes.}
Two one-line consequences connect our theory to empirical budgets:
\begin{enumerate}[label=(\alph*),itemsep=1pt,topsep=2pt]
  \item \textbf{Branch-point headroom ceiling:} partition actions at branch state $\mathbf o$ into $\mathcal G$ and $\mathcal B$ with bad-mode mass $m=\pi_+(\mathcal B|\mathbf o)$, $Q^*(\mathbf o)=\operatorname{ess\,sup}_{\pi_+} Q^{\pi_+}(\mathbf o,\cdot)$, and conditional shortfalls $\epsilon=Q^*-\mathbb E_{\pi_+}[Q^{\pi_+}|\mathcal G]$ and $\Delta=Q^*-\mathbb E_{\pi_+}[Q^{\pi_+}|\mathcal B]$. For any base policy $\pi_+$ (population $p_+$ or learned $\widehat\pi_+$), any reweighting $\widetilde\pi\ll\pi_+$ satisfies
  \begin{equation}
  \mathbb E_{\widetilde\pi}[A^+(\mathbf o,\cdot)] \le m\,\Delta + (1-m)\,\epsilon.
  \label{eq:bad-mode-ceiling}
  \end{equation}
  In the binary case where $Q^{\pi_+}(\mathbf o,\mathbf a)\in\{Q^*, Q^*-\Delta\}$ ($\epsilon=0$) with guided mass $\widetilde m=\widetilde\pi(\mathcal B|\mathbf o)$, local gain is $\Delta(m-\widetilde m)\le \Delta m$. When good modes are near-optimal ($\epsilon\approx 0$) and full teleoperation drives $m\to 0$, headroom over $\pi_+$ vanishes for all $\beta,r$, though guidance can still counteract shared-network leakage up to $\pi_+$'s ceiling.
  \item \textbf{Amplified negative-branch error:} letting $\mathbf e_+=\widehat{\mathbf v}_+-\mathbf v_+$ and $\mathbf e_r=\widehat{\mathbf v}_r-\mathbf v_r$ be estimation errors,~\Cref{eq:cfg-guidance} gives
  \begin{equation}
  \widehat{\mathbf v}_{\mathrm{cfg}} - \mathbf v_{\mathrm{cfg}}
  = \mathbf e_+ + (\beta-1)(\mathbf e_+ - \mathbf e_r).
  \label{eq:velocity-error}
  \end{equation}
  For $\beta>1$, contrast error scales by $(\beta-1)$, matching degraded CFG on small negative pools.
\end{enumerate}
\Cref{prop:guidance-improvement} and~\Cref{eq:bad-mode-ceiling} govern idealized test-time reweighting ($\beta>1$). Practical velocity guidance approximates $\widetilde\pi_{\beta,r}$, and joint-training representation effects at $\beta=1$ lie outside these bounds.

% !TeX root = ../main.tex
\section{Experiments}
\label{sec:experiments}
We evaluate \method{} on seven RoboTwin tasks ($p_{\mathrm{teleop}}\in\{0\%,25\%,100\%\}$) and three physical dual-arm tasks, plus ablations and 28-checkpoint diagnostics.

\subsection{Experimental setup}
\label{sec:experimental-setup}
\label{sec:comparison-protocol}
\begin{figure*}[t]
  \centering
  \begin{subfigure}[t]{0.30\textwidth}
    \centering
    \includegraphics[width=\linewidth]{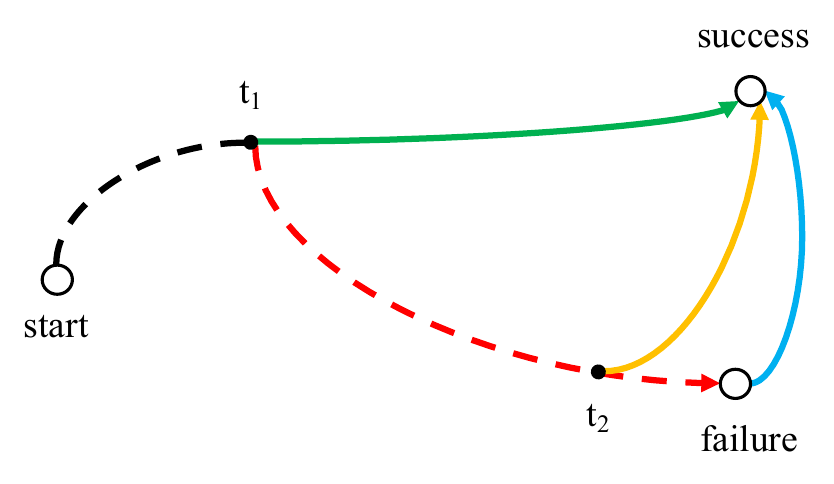}
    \caption{HG-DAgger}
  \end{subfigure}\hfill
  \begin{subfigure}[t]{0.30\textwidth}
    \centering
    \includegraphics[width=\linewidth]{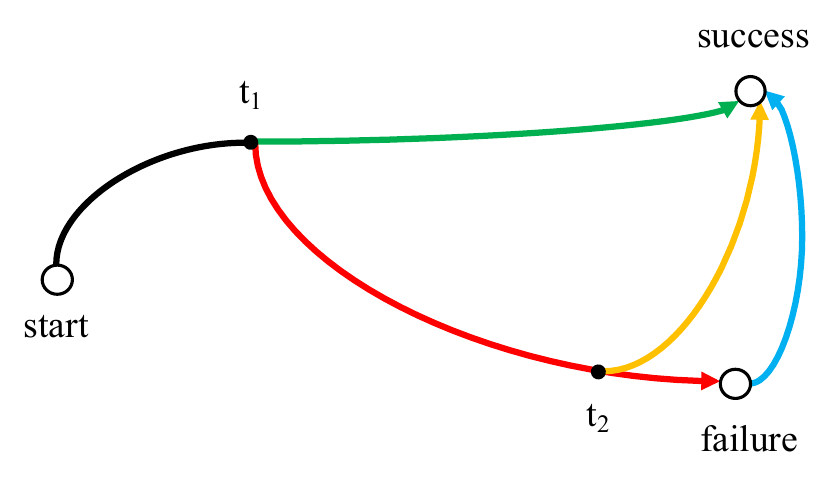}
    \caption{RECAP}
  \end{subfigure}\hfill
  \begin{subfigure}[t]{0.30\textwidth}
    \centering
    \includegraphics[width=\linewidth]{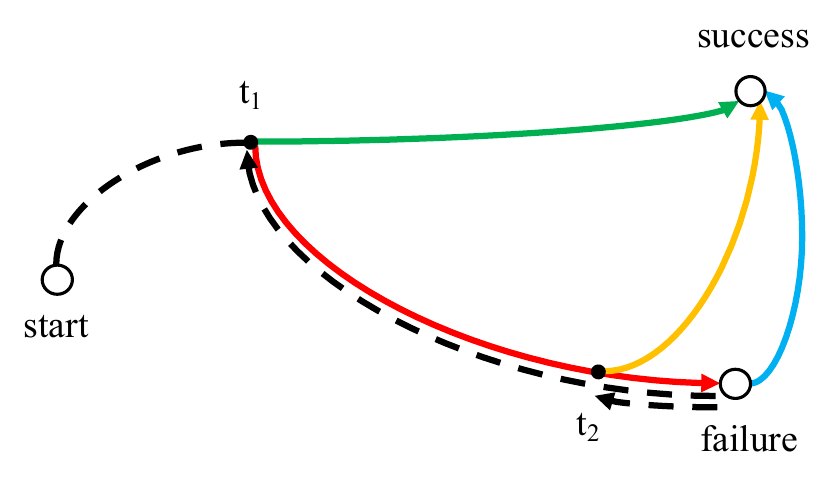}
    \caption{CFG-DAgger}
  \end{subfigure}
  \caption{Training data per failing rollout ($t_1, t_2$: candidate branch points $t_b$). HG-DAgger uses only expert corrections (green, orange, blue) and discards failures (dashed red). RECAP trains on all frames of demos, corrections, and full failed rollouts (solid black, red, and corrections). \method{} trains strictly on demos, corrections, and local $H=50$ deviation windows after $t_b$ (red), with dropout ($p=0.3$) inducing $I=\varnothing$, excluding dashed black prefixes and rollback arrows.}
  \label{fig:data-usage}
\end{figure*}

\paragraph{Tasks, baselines, and protocol.}
All methods post-train $\pi_{0.5}$~\cite{black2025pi05} on seven RoboTwin tasks~\cite{mu2025robotwin} (\Cref{tab:sim-results}) and three physical dual-arm AgileX PiPER tasks (Ethernet insertion, cup stacking, and block placement). Each policy predicts $H=50$ steps from three cameras, proprioception, and a language instruction (Supplementary~\Cref{app:data}). In simulation, SimPT~\cite{wang2026simpt} marks $t_b$ automatically, restores the saved simulator state, and queries CuRobo~\cite{sundaralingam2023curobo} for expert corrections (we refer to these automated expert corrections as teleoperation budgets). On physical hardware, human operators mark branch points and teleoperate corrections. We compare four recipes on the same interaction pool (\Cref{fig:data-usage}). \textbf{SFT} trains on initial demonstrations (50 per task in simulation, 100 on hardware), and \textbf{HG-DAgger} adds expert corrections. \textbf{RECAP} fits a SigLIP+Gemma-270M critic across all trajectories and trains on all advantage-labeled frames (Supplementary~\Cref{app:baselines}). \textbf{\method{}} trains on initial demonstrations, positive corrections, and local failure deviations ($p=0.3$, no critic).

In simulation, one round of the shared SFT policy collects the full failure pool (100\% neg, 68--180 failures/task). All methods exclude successful autonomous rollouts to avoid self-distillation confounds (original $\pi^*_{0.6}$ RECAP ingests them). We evaluate $p_{\mathrm{teleop}}\in\{0\%,25\%,100\%\}$ using nested unpadded prefixes at $0\%$ and $25\%$ (sharing action normalization across HG-DAgger and \method{} at $25\%$) and full 1:1 paired segments at $100\%$ (Supplementary~\Cref{app:data,app:training-settings}). All simulation policies are evaluated on 200 canonical held-out scenes/task (1,400 matched scenes) via 10-step Euler integration ($r=-$ primary). Evaluated checkpoints appear in Supplementary~\Cref{tab:selected-steps}, with identical $25\%$ \method{} checkpoints across~\Cref{tab:sim-results,tab:neg-pool-ablation,tab:reference-ablation} (Supplementary~\Cref{app:execution,app:sim-evaluation}). Following CFGRL~\cite{frans2025cfgrl}, primary results use fixed global $\beta=2.0$ plus a 5-level $\beta\in\{1.0,1.5,2.0,2.5,3.0\}$ sweep at $25\%$. Exact two-sided paired McNemar tests evaluate test-scene variance per trained checkpoint. Physical tasks (\Cref{sec:results,tab:real-results}) use the same mixed-budget protocol without continuous takeover, sharing 100 demos, 200 failed rollouts, and 25 optional Rollback corrections/task ($p_{\mathrm{teleop}}=12.5\%$, 10 trials/policy).

\subsection{Simulation results: 1D teleoperation sweep}
\label{sec:sim-results}

\begin{table*}[t]
\centering\footnotesize
\setlength{\tabcolsep}{4.5pt}
\caption{Simulation success rates (\%) on seven RoboTwin tasks (200 held-out scenes/task, 1,400 total) across $p_{\mathrm{teleop}}\in\{0\%,25\%,100\%\}$ (100\% neg, primary $r=-$, fixed global $\beta=2.0$ per CFGRL~\cite{frans2025cfgrl}). Evaluated checkpoints per task are listed in Supplementary~\Cref{tab:selected-steps}, with identical $25\%$ \method{} checkpoints across~\Cref{tab:sim-results,tab:neg-pool-ablation,tab:reference-ablation}. Bottom rows show unguided $\beta=1.0$ and oracle Best-5 on test scenes. Bold marks the best method per budget.}
\label{tab:sim-results}
\begin{tabular}{lccccccc}
\toprule
 & \multicolumn{2}{c}{$0\%$ Teleop (Failures only)} & \multicolumn{3}{c}{$25\%$ Teleop (Mixed)} & \multicolumn{2}{c}{$100\%$ Teleop (Full 1:1)} \\
\cmidrule(lr){2-3}\cmidrule(lr){4-6}\cmidrule(l){7-8}
Task & SFT & \method{} & HG-DAgger & RECAP & \method{} & HG-DAgger & \method{} \\
\midrule
Place Can Basket & \textbf{77.0} & 74.5 & 65.5 & 77.5 & \textbf{82.5} & \textbf{82.0} & 81.0 \\
Move Can Pot & 43.5 & \textbf{57.5} & 50.5 & \textbf{63.0} & 58.5 & \textbf{90.5} & 89.0 \\
Beat Block Hammer & 14.0 & \textbf{60.5} & 64.0 & 78.5 & \textbf{86.0} & \textbf{96.5} & 93.5 \\
Place Empty Cup & 88.5 & \textbf{90.0} & \textbf{92.0} & 85.5 & 85.0 & 89.0 & \textbf{93.5} \\
Stack Blocks Two & \textbf{75.0} & 74.0 & \textbf{83.5} & 70.0 & 79.5 & 86.5 & \textbf{88.0} \\
Lift Pot & \textbf{95.5} & 92.5 & 91.0 & 87.0 & \textbf{97.5} & \textbf{97.0} & 96.5 \\
Handover Block & \textbf{52.5} & 49.5 & 56.0 & 29.5 & \textbf{58.0} & 69.5 & \textbf{73.5} \\
\midrule
Macro-avg ($\beta=2.0$, 1,400) & 63.71 & \textbf{71.21} & 71.79 & 70.14 & \textbf{78.14} & 87.29 & \textbf{87.86} \\
Unguided ($\beta=1.0$, 1,400) & 63.71 & 70.00 & 71.79 & 70.29 & 75.57 & 87.29 & 81.64 \\
Best-5 (oracle $\beta$ on test) & -- & -- & -- & 71.50 & 79.07 & -- & -- \\
\bottomrule
\end{tabular}
\end{table*}

\paragraph{Zero teleoperation ($p_{\mathrm{teleop}}=0\%$).}
\Cref{tab:sim-results} reports fixed-$\beta=2.0$ results. With marked failures alone and zero corrections, \method{} reaches 71.21\% (997/1,400) vs.\ 63.71\% (892/1,400) for SFT (+7.50pp, $p=1.86\times10^{-8}$). Gains concentrate on low-SFT tasks with early errors: \emph{Beat Block Hammer} (+93 of +105, 14.0\% to 60.5\%) and \emph{Move Can Pot} (43.5\% to 57.5\%). Excluding \emph{Beat Block Hammer}, \method{} improves by +1.00pp over SFT (73.00\% vs.\ 72.00\%, $p=0.48$). Of the +105 gain, +88 episodes arise at $\beta=1.0$ (70.00\%) via joint negative-conditioned training and +17 arise from $\beta=2.0$ guidance.

\paragraph{Low teleoperation ($p_{\mathrm{teleop}}=25\%$).}
At fixed $\beta=2.0$, \method{} reaches 78.14\% (1,094/1,400), beating HG-DAgger (71.79\%, 1,005/1,400) by +6.36pp ($p=4.72\times10^{-6}$, 5 of 7 tasks) and RECAP (70.14\%, 982/1,400) by +8.00pp ($p=3.01\times10^{-9}$, 5 of 7 tasks). Even with an earlier \emph{Place Can Basket} HG-DAgger checkpoint (73.07\%), \method{} leads by +5.07pp ($p=2.79\times10^{-4}$; Supplementary~\Cref{app:sim-evaluation}). Both components are significant: $\beta=1.0$ joint training adds +53 episodes over HG-DAgger (75.57\% vs.\ 71.79\%, $p=7.01\times10^{-3}$), and CFG ($\beta=1\to 2$) adds +36 episodes (+2.57pp, $p=0.0165$, 5 wins, 2 ties, 0 losses). Across the 5-level $\beta$ sweep (Supplementary~\Cref{app:sim-evaluation}), \method{} reaches 79.07\% vs.\ 71.50\% for RECAP, and fixed-$\beta=2.0$ \method{} beats oracle Best-5 RECAP by +6.64pp ($p=6.29\times10^{-7}$). Excluding \emph{Beat Block Hammer}, \method{} beats RECAP by +8.08pp ($p=1.52\times10^{-8}$) and HG-DAgger by +3.75pp ($p=0.0106$).

\paragraph{Why RECAP degrades under high failure rates.}
Across all seven tasks, RECAP's $r=\varnothing$ and $r=-$ branches tie at $\beta=2.0$ (982 vs.\ 982, $p=1.000$), and all five tested $\beta$ levels stay at or below 70.29\% (Supplementary~\Cref{app:baselines}). On long-horizon \emph{Handover Block} (183,053 frames), positive trajectories comprise 21.3\% (39,053 frames), whereas failed rollouts occupy 78.7\% (144,000 frames). In total, 42.0\% of all frames (76,797) receive $I=1$, combining 37,135 frames from positive trajectories with 39,662 from failed rollouts. Thus 51.6\% of RECAP's positive pool (including 30,568 post-$t_b$ failure frames, 39.8\%) comes from failed rollouts. Under global quantile thresholding, this leakage is structural because Bellman cancellation leaves doomed post-$t_b$ states with near-zero $N$-step TD advantage ($\mathbb E_\pi[A^\pi(\mathbf o,\cdot)]=0$). This contamination drops RECAP's $\beta=1.0$ base rate to 28.5\% (below SFT's 52.5\%) and eliminates CFG lift across all tasks (984 to 982, $p=0.939$). Excluding \emph{Handover Block}, \method{} still leads RECAP by +4.58pp (81.50\% vs.\ 76.92\%; Supplementary~\Cref{app:baselines}).

\paragraph{Full teleoperation ($100\%$) and bad-mode residual $m(\pi_+)$.}
At $p_{\mathrm{teleop}}=100\%$, \method{} at $\beta=2.0$ (87.86\%, 1,230/1,400) matches HG-DAgger (87.29\%, 1,222/1,400; +0.57pp, $p=0.643$), though tasks are not saturated (\emph{Handover Block} sits at 69.5\%/73.5\%). To diagnose headroom over $\pi_+$ (\Cref{eq:bad-mode-ceiling}), we measure the \emph{branch-point bad-mode residual} $m(\pi_+)$, a two-prototype Voronoi proxy for the DAgger mistake rate~\cite{ross2011reduction} that treats $\mathbf a_b^{\mathrm{corr}}$ as near-optimal. At each branch state $\mathbf o_b$, we sample $K=16$ chunks ($H=50$) from $\pi_+$ and record the fraction closer in $L_2$ to $\mathbf a_b^-$ than $\mathbf a_b^{\mathrm{corr}}$. For pure-positive baselines (SFT and HG-DAgger, approximating $p_+$), $m(\pi_+)$ drops 90-fold across budgets: $0.881$ ($0\%$), $0.374$ ($25\%$), and $0.010$ ($100\%$; Supplementary~\Cref{app:sim-evaluation}). At 100\%, unguided \method{} ($\beta=1.0$) underfits $p_+$ (81.64\% vs.\ 87.29\%) from multi-branch capacity sharing. Applying $\beta=2.0$ counteracts multi-branch cross-condition leakage in the shared network (+6.21pp across all 7 tasks) to recover HG-DAgger's ceiling, whereas~\Cref{eq:velocity-error} amplifies random finite-sample variance. With full 1:1 corrections, single-branch HG-DAgger is thus more compute-efficient, while \method{} excels at low budgets.

\subsection{Real-world results}
\label{sec:results}
\begin{table}[t]
\centering\footnotesize
\setlength{\tabcolsep}{3.5pt}
\caption{Physical dual-arm evaluation (10 trials/task, 30 total; 100 demos, 200 failures, 25 corrections, $p_{\mathrm{teleop}}=12.5\%$, $\beta=2.0$). Upper: successes; lower: progress (Supplementary~\Cref{app:task-evaluation}). $^\dagger$Ethernet SFT omitted (cup/block SFT: 20.0\% / 46.0\%).}
\label{tab:real-results}
\begin{tabular}{@{}lcccc@{}}
\toprule
Task & SFT & HG-DAgger & RECAP & \method{} \\
\midrule
\multicolumn{5}{@{}l}{\emph{Successes (/10)}} \\
Ethernet insertion & --$^\dagger$ & 3 & 2 & \textbf{4} \\
Cup stacking & 3 & 7 & 7 & \textbf{8} \\
Block placement & 1 & 6 & 5 & \textbf{8} \\
Macro-average (\%) & --$^\dagger$ & 53.3 & 46.7 & \textbf{66.7} \\
\midrule
\multicolumn{5}{@{}l}{\emph{Progress score}} \\
Ethernet insertion (/30) & --$^\dagger$ & 15 & 12 & \textbf{17} \\
Cup stacking (/50) & 29 & 42 & 38 & \textbf{46} \\
Block placement (/50) & 17 & 37 & 35 & \textbf{42} \\
Mean normalized (\%) & --$^\dagger$ & 69.3 & 62.0 & \textbf{77.6} \\
\bottomrule
\end{tabular}
\end{table}

\Cref{tab:real-results} evaluates physical deployment under the same mixed-budget regime ($p_{\mathrm{teleop}}=12.5\%$, 25 corrections of 200 failures/task) with on-the-spot $t_b$ marking during rollout collection. Across 30 trials at $\beta=2.0$, \method{} leads every task with 66.7\% mean success (20/30), beating HG-DAgger (53.3\%, +13.3pp), RECAP (46.7\%, +20.0pp), and SFT on cup (8/10 vs.\ 3/10) and block (8/10 vs.\ 1/10). Progress scores (Supplementary~\Cref{app:task-evaluation}) match this ranking on every task: 77.6\% vs.\ 69.3\% HG-DAgger (+8.2pp), 62.0\% RECAP (+15.6pp), and 46.0\% SFT on cup/block. Unlike HG-DAgger (which discards failures) and RECAP (noisy critic labels), \method{} turns marked failures into local negative guidance without a critic.

\subsection{Ablations and offline theory verification}
\label{sec:component-analysis}

\begin{table}[t]
\centering\footnotesize
\setlength{\tabcolsep}{3.5pt}
\caption{Negative-pool ablation at fixed $p_{\mathrm{teleop}}=25\%$ (shared normalization, fixed $\beta=2.0$, 200 scenes/task). 0\% and 100\% neg use the exact checkpoints from~\Cref{tab:sim-results}. Evaluated steps for all columns are listed in Supplementary~\Cref{tab:selected-steps}.}
\label{tab:neg-pool-ablation}
\begin{tabular}{@{}lccc@{}}
\toprule
Task ($25\%$ Teleop) & 0\% (HG) & 25\% ($\approx$1:1) & 100\% (Full) \\
\midrule
Place Can Basket & 65.5 & 75.0 & \textbf{82.5} \\
Move Can Pot & 50.5 & 56.0 & \textbf{58.5} \\
Beat Block Hammer & 64.0 & 68.5 & \textbf{86.0} \\
Place Empty Cup & 92.0 & \textbf{92.5} & 85.0 \\
Stack Blocks Two & \textbf{83.5} & 72.0 & 79.5 \\
Lift Pot & 91.0 & 93.5 & \textbf{97.5} \\
Handover Block & 56.0 & \textbf{69.5} & 58.0 \\
\midrule
7-Task mean (1,400) & 71.79 & 75.29 & \textbf{78.14} \\
6-Task mean (ex.\ Handover) & 74.42 & 76.25 & \textbf{81.50} \\
\bottomrule
\end{tabular}
\end{table}

\begin{figure}[t]
  \centering
  \includegraphics[width=0.78\linewidth]{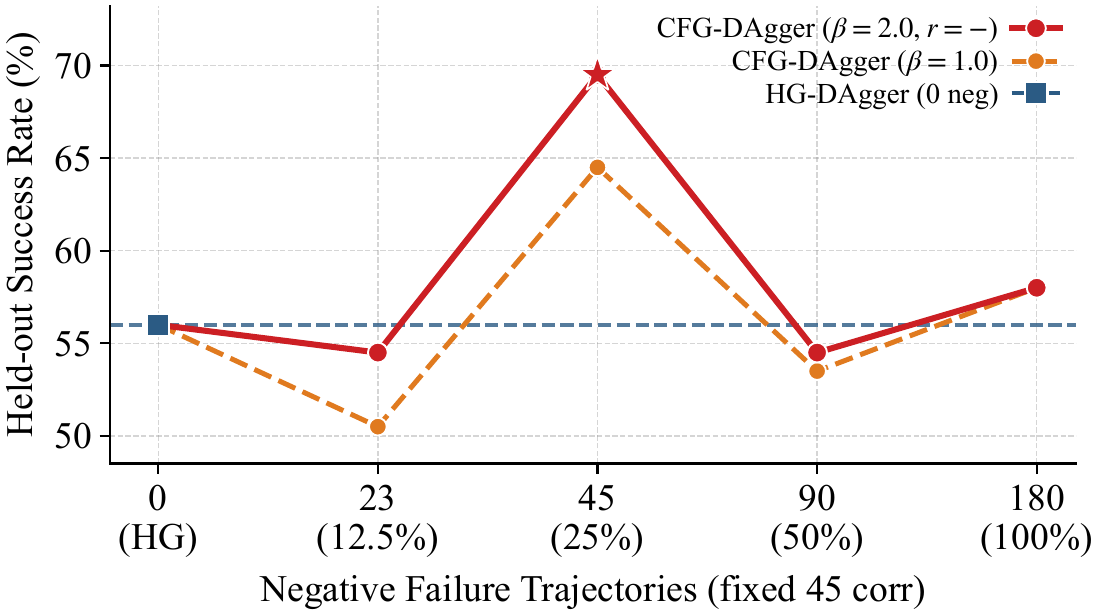}
  \caption{Five-point negative-pool curve on \emph{Handover Block} ($p_{\mathrm{teleop}}=25\%$, 45 corrections). The 1:1 pool (45 failures) peaks at 69.5\% ($p\le0.012$ vs.\ others), while CFG lift ($\beta=1\to 2$) drops from +4.0/+5.0pp (23/45) to +1.0/0.0pp (90/180).}
  \label{fig:neg-pool-inverted-u}
\end{figure}

\paragraph{Negative-pool scaling, window truncation, and $t_b$ robustness.}
\Cref{tab:neg-pool-ablation} varies negative-pool size at $p_{\mathrm{teleop}}=25\%$ with identical normalization (single-seed runs). On the six tasks excluding \emph{Handover Block}, expanding from 25\% neg (17--27 failures) to 100\% neg (68--108 failures) adds +5.25pp (+63 episodes, $p=1.31\times10^{-4}$; +2.86pp, $p=0.0348$ across all seven). Across those six tasks at 25\% neg, CFG ($\beta=1\to 2$) shows a marginal drop (945 to 915, $-$2.50pp, $p=0.058$), consistent with~\Cref{eq:velocity-error}. At 100\% neg, CFG turns positive (+36 episodes, +3.00pp, $p=7.09\times10^{-3}$).

On \emph{Handover Block} (180 failures, 1.7--2.6$\times$ other tasks), a five-point sweep (\Cref{fig:neg-pool-inverted-u}) peaks at 1:1 (45 failures, 69.5\%, $p\le0.012$ vs.\ others). Smaller (23, 54.5\%) and larger pools (90/180, 54.5\%/58.0\%) score lower and cut CFG lift to +1.0/0.0pp via positive dilution. On \emph{Beat Block Hammer} (Supplementary~\Cref{tab:fullneg-ablation}), full suffixes $[t_b, t_{\mathrm{end}})$ draw 74.3\% of starts from late tails. Even at matched 32.6\% negative share, $\beta=2.0$ drops 14.5pp (86.0\% to 71.5\%, $p=4.22\times10^{-4}$). In the two-task $t_b$ ablation (Supplementary~\Cref{tab:tb-robustness}), $\pm 15$-frame jitter holds close on multi-stage \emph{Place Can Basket} (79.0\% vs.\ 82.5\%, $p=0.360$; CFG lift +4.0pp). Larger $\pm 30$-frame jitter drops $-$8.0pp ($p=0.033$), and removing $t_b$ ($[0,t_{\mathrm{end}})$) drops $-$10.0pp (72.5\%, $p=0.0091$) while eliminating CFG lift (+8.0pp, $p=0.029$, to 0.0pp). On short single-stage \emph{Beat Block Hammer}, $\pm 15$-frame jitter holds (90.5\% vs.\ 86.0\%, $p=0.176$; CFG lift +5.5pp), and removing $t_b$ reaches 89.5\% via $\beta=1.0$ outcome conditioning (88.5\%, +1.0pp lift, $p=0.845$) as failures diverge early.

\begin{table}[t]
\centering\footnotesize
\setlength{\tabcolsep}{2.2pt}
\caption{Guidance-reference ablation on the exact $25\%$ \method{} checkpoints from~\Cref{tab:sim-results} across $\beta\in\{2.0,2.5,3.0\}$ (4,200 rollouts/reference). Both stay stable, and $r=-$ averages +1.00pp higher ($\beta_{\mathrm{eff}}\le\beta$ for $r=\varnothing$ by~\Cref{eq:velocity-equivalence}).}
\label{tab:reference-ablation}
\begin{tabular}{@{}lcc@{}}
\toprule
Task ($25\%$ Teleop) & $r=-$ (2.0 / 2.5 / 3.0) & $r=\varnothing$ (2.0 / 2.5 / 3.0) \\
\midrule
Place Can Basket & 82.5 / 78.5 / 77.5 & 78.5 / 77.0 / 79.5 \\
Move Can Pot & 58.5 / 56.5 / 54.5 & 56.5 / 57.0 / 57.0 \\
Beat Block Hammer & 86.0 / 80.5 / 81.0 & 86.0 / 86.0 / 80.5 \\
Place Empty Cup & 85.0 / 86.5 / 88.0 & 85.0 / 86.0 / 85.0 \\
Stack Blocks Two & 79.5 / 78.5 / 78.5 & 79.0 / 78.5 / 79.0 \\
Lift Pot & 97.5 / 96.0 / 96.5 & 96.0 / 94.5 / 95.5 \\
Handover Block & 58.0 / 55.0 / 60.5 & 53.5 / 51.5 / 52.5 \\
\midrule
7-Task mean by $\beta$ & \textbf{78.14} / \textbf{75.93} / \textbf{76.64} & 76.36 / 75.79 / 75.57 \\
3-$\beta$ overall mean & \textbf{76.90} & 75.90 \\
\bottomrule
\end{tabular}
\end{table}

\paragraph{Reference stability and offline verification of~\Cref{eq:velocity-equivalence,eq:bad-mode-ceiling}.}
\Cref{tab:reference-ablation} compares $r=-$ and $r=\varnothing$ on identical weights across $\beta\in\{2.0,2.5,3.0\}$ (4,200 paired rollouts each). Both stay stable under $H=50$ truncation (full suffixes degrade $r=-$; Supplementary~\Cref{tab:fullneg-ablation}), and $r=-$ averages +1.00pp higher (76.90\% vs.\ 75.90\%), consistent with~\Cref{eq:velocity-equivalence}. Across 28 \method{} checkpoints, offline diagnostics (Supplementary~\Cref{fig:theory-diag,tab:offline-m-regimes,tab:offline-velocity-id}) confirm both predictions. At $25\%$ teleoperation, generalization seeds $\approx$26\% positive support on \emph{unseen} branches, yielding $6.7\times$ larger absolute reduction ($-0.107$ vs.\ $-0.016$; 14\% vs.\ 39\% relative drop from 0.041). At $0\%$, in-sample $\mathbf a_b^-\in\mathcal D^-$ yields $m(1)=1.000\to 1.000$, while $100\%$ leaves minimal headroom ($0.021\to 0.010$). On the 14 checkpoints at $25\%$ teleoperation, with $\mathbf d_r=\mathbf v_+-\mathbf v_r$ and empirical $\widehat{\mathbf d}_r=\widehat{\mathbf v}_+-\widehat{\mathbf v}_r$,~\Cref{eq:velocity-equivalence} predicts collinearity and $\|\mathbf d_\varnothing\|/\|\mathbf d_-\|=1-\eta_t=\mathbb P(I=0\mid\mathbf x_t,t,\mathbf o,I\neq\varnothing)$. Learned contrasts align closely ($\cos\in[0.866,0.896]$), separate failure from positive chunks near data ($t\le 0.5$), and converge to the negative prior near noise ($t=0.9$). Shrinking the negative pool $4\times$ halves the norm ratio and cuts $r=\varnothing$ reduction ($-$0.080 to $-$0.033), while $r=-$ stays steady.

% !TeX root = ../main.tex
\section{Limitations}
\label{sec:limitations}
Our study has five limitations. First, hardware reverse replay only approximately restores shifted objects or contacts. Second, \method{} requires manual $t_b$ marking on hardware (automated via SimPT~\cite{wang2026simpt} in simulation). Outcome critics remain preferable when failure onset cannot be marked, and annotation timing remains future work. Third, negative windows can contain valid pre-divergence actions, and large unpaired failure pools exhibit task-dependent trade-offs (as on \emph{Handover Block}). Fourth,~\Cref{prop:guidance-improvement} assumes $\rho(\mathbf o)>0$ (excluding $\rho=0$ states without positive data) and sets $\widetilde\pi_{\beta,-}=\pi_+$ at $\rho=1$. Neural velocity approximation and $\beta=1$ joint training lie outside the bounds, while $\beta>1$ doubles velocity calls (HG-DAgger suffices at $100\%$). Fifth, simulation uses one training seed across 200 scenes/task (with a single-fold 1,000-step RECAP critic), so paired McNemar $p$-values reflect test-scene variance per seed.

% !TeX root = ../main.tex
\section{Conclusion}
\label{sec:conclusion}
We introduced \collection{} and \method{}, a critic-free VLA post-training framework that turns teleoperation-free failures into nearly free gains under scarce corrections. One conditional flow policy with uniform dropout enables both guidance references; our analysis unifies policy improvement, proves population velocity equivalence, and links test-time headroom to residual branch-point bad-mode mass. Across seven RoboTwin tasks ($\beta=2.0$), \method{} lifts mean success from failures alone at 0\% teleoperation (+7.50pp over SFT, mainly on early-error tasks), raises it beyond 1:1 pairing at 25\% (75.29\% to 78.14\%, beating HG-DAgger and RECAP), and reaches the 100\% teleoperation ceiling where single-branch HG-DAgger suffices. Three physical dual-arm tasks mirror this low-budget advantage (66.7\% mean success vs.\ 53.3\% HG-DAgger, 46.7\% RECAP).

\hypertarget{main-text-end}{}
% Flush main-text floats before starting the statement and references.
\clearpage
% !TeX root = ../main.tex
\section*{LLM usage statement}
LLM-based coding and writing assistants (OpenAI Codex/ChatGPT, Claude, and Gemini) assisted with repository setup, experiment orchestration, plotting scripts, and numerical auditing. They also assisted with drafting prose and equations from internal technical reports, as well as local LaTeX compilation and layout inspection. All reported policy metrics come from executed simulator and physical robot evaluations.

{\small
\bibliographystyle{ieeenat_fullname}
\bibliography{references}
}
% Author as a combined document; scripts/build-local.sh exports separate submission PDFs.
\clearpage
\appendix
\setcounter{page}{1}
\renewcommand{\thepage}{S\arabic{page}}
\setcounter{equation}{0}
\renewcommand{\theequation}{S\arabic{equation}}
\renewcommand{\theHequation}{supp.\arabic{equation}}
\setcounter{table}{0}
\renewcommand{\thetable}{S\arabic{table}}
\renewcommand{\theHtable}{supp.\arabic{table}}
\setcounter{figure}{0}
\renewcommand{\thefigure}{S\arabic{figure}}
\renewcommand{\theHfigure}{supp.\arabic{figure}}
\maketitlesupplementary
\hypertarget{supplement-start}{}

% !TeX root = ../main.tex
\section{Data interface and segment aggregation}
\label{app:data}

\subsection{Observations and action chunks}
Each policy context comprises three camera views, proprioceptive robot state, and a language task instruction, while actions are predicted as $H=50$ step chunks. The three physical dual-arm tasks run on an AgileX PiPER bimanual platform (two 6-DoF follower arms with bilateral leader-follower teleoperation via CAN bus) equipped with three Orbbec Dabai DC1 cameras (one overhead and two wrist-mounted). Physical episodes record end-effector proprioception and 20-dimensional end-effector action vectors at 30\,Hz. The seven RoboTwin simulation tasks use three camera views alongside 14-dimensional joint and gripper state and action vectors, which the model zero-pads to 32 dimensions. Action generation and output conversion are detailed in~\Cref{app:execution}.

\subsection{Segment construction}
In \method{}, recorded trajectories are segmented at episode boundaries and control-authority transitions, and every positive or negative chunk start frame is drawn from its source segment. Demonstrations and Rollback expert corrections enter $\mathcal D^+$ with indicator $I=1$, while local failure deviation windows (from both Rollback interventions and failed autonomous evaluation rollouts) enter $\mathcal D^-$ with indicator $I=0$. Nominal rollout prefixes preceding $t_b$, successful autonomous rollouts, and backward reset motions are excluded from training. During training, positive and negative indicators are independently dropped to $I=\varnothing$ with probability $p=0.3$ (\Cref{app:objective}).

In simulation ($H=50$), SimPT~\cite{wang2026simpt} marks $t_b$ automatically, restores the saved simulator state, and queries CuRobo~\cite{sundaralingam2023curobo} for expert corrections. At $p_{\mathrm{teleop}}\in\{0\%,25\%\}$, every failing rollout from the shared SFT deployment round contributes negative chunk start frames in $[t_b, \min(t_b+50, t_{\mathrm{end}}))$. Each failure yields up to 50 unpadded start frames (avoiding synthetic tail padding), predicting complete 50-step chunks within the episode so predicted actions can reach $t_b+98$. At $p_{\mathrm{teleop}}=25\%$, expert corrections form a nested prefix under one fixed per-task episode permutation, and HG-DAgger and \method{} share identical action normalization statistics. Full 1:1 paired segments are used at $p_{\mathrm{teleop}}=100\%$. \Cref{tab:sim-dataset-ledger} lists exact episode and valid-frame counts for the unpadded $0\%$ and $25\%$ pools across all seven tasks.

For the physical dual-arm tasks ($H=50$), each task shares 100 initial demonstrations and a pool of 200 Rollback/failed rollouts, retaining expert corrections on the first 25 episodes ($p_{\mathrm{teleop}}=12.5\%$) and stripping corrections from the remaining 175 failure-only episodes. On failure-only trajectories without a paired correction, the operator marks a pre-failure branch point $t_b$ on the spot during rollout collection to extract the local negative window $[t_b, \min(t_b+50, t_{\mathrm{end}}))$. Optional Rollback corrections are collected on recoverable failures via reverse action replay. All positive demonstrations, expert corrections, and full-trajectory RECAP episodes extract strictly complete 50-step windows within valid source segments (dropping the final 49 start frames of each episode to prevent repeat-last-action tail padding), and HG-DAgger and \method{} share identical action normalization statistics on every task. Initial demonstrations pass a motion filter to remove stationary frames, whereas corrective and deviation segments retain all frames. On Ethernet insertion, 337 unpadded ($\ge 50$-frame) failure segments yield a natural 14.2\% negative start share and are sampled uniformly without rebalancing. On cup stacking and block placement, where operators frequently halt failing rollouts early, negative segments with at least $M=20$ real frames are retained (covering the 14-frame asynchronous execution horizon at 3\,Hz with zero execution-window padding; 269 and 350 failure segments respectively) and mildly balanced to a 12\% negative batch share during \method{} training.

\begin{table*}[t]
\centering\footnotesize
\setlength{\tabcolsep}{4pt}
\caption{Exact simulation dataset ledger (valid 50-step start frames) across all seven RoboTwin tasks under the unified single-round protocol. Initial demonstrations consist of 50 episodes per task. At $p_{\mathrm{teleop}}=25\%$, 25\% neg and 100\% neg share identical normalization statistics and nested failure subsets, and \emph{100\% Neg share} is computed over Demo + 25\% Corr + 100\% Neg.}
\label{tab:sim-dataset-ledger}
\begin{tabular}{@{}lrrrrr@{}}
\toprule
Task & Demo (50 ep) & 25\% Corr (ep / frames) & 25\% Neg (ep / frames) & 100\% Neg (ep / frames) & 100\% Neg share \\
\midrule
Place Can Basket & 18,022 & 23 / 3,402 & 23 / 1,150 & 93 / 4,650 & 17.8\% \\
Move Can Pot & 9,611 & 24 / 999$^\ddagger$ & 27 / 1,350 & 108 / 5,359 & 33.6\% \\
Beat Block Hammer & 6,640 & 16 / 64$^{\dagger\ddagger}$ & 18 / 821 & 69 / 3,243 & 32.6\% \\
Place Empty Cup & 11,264 & 18 / 1,146 & 18 / 900 & 70 / 3,500 & 22.0\% \\
Stack Blocks Two & 22,507 & 19 / 4,029 & 19 / 950 & 75 / 3,700 & 12.2\% \\
Lift Pot & 6,867 & 16 / 1,985$^\ddagger$ & 17 / 850 & 68 / 3,400 & 27.8\% \\
Handover Block & 20,535 & 45 / 7,115 & 45 / 2,250 & 180 / 9,000 & 24.6\% \\
\bottomrule
\end{tabular}

\vspace{3pt}
\begin{minipage}{0.92\textwidth}
\centering\footnotesize
$^\dagger$Short correction segments on \emph{Beat Block Hammer} leave 64 unpadded 50-step start frames across 16 corrections, matched identically across HG-DAgger and \method{}.
$^\ddagger$On three tasks, 1--3 failures in the 25\% prefix lack valid 50-step CuRobo corrections and contribute negative windows only.
\end{minipage}
\end{table*}

% !TeX root = ../main.tex
\section{Policy training details}
\label{app:objective}
\label{app:training-settings}

We post-train $\pi_{0.5}$ using its standard flow-matching velocity loss~\cite{black2025pi05} strictly over the positive and negative pools $\mathcal D^+$ and $\mathcal D^-$ with uniform sampling across all retained chunks and unit negative loss weight. We encode $I=1$ and $I=0$ by appending \texttt{Advantage: positive} or \texttt{Advantage: negative} to the language instruction $\ell$. Both positive and negative samples independently drop this suffix with probability $p=0.3$, leaving $\mathbf o$, robot proprioception, and $\ell$ unchanged to train the unconditional branch ($I=\varnothing$). No separate unlabeled nominal rollout pool is included in training.

\paragraph{Loss and optimization.}
In simulation, the velocity loss averages squared error across the $50\times32$ action tensor. Every post-training run initializes from the same pretrained $\pi_{0.5}$ checkpoint using seed 42, AdamW with moments $(0.9,0.95)$, $\epsilon=10^{-8}$, weight decay $10^{-10}$, gradient-norm clipping at 1.0, effective batch size 128, and EMA decay 0.99. Simulation training step caps scale with task horizon and dataset size. Short-horizon tasks (\emph{Move Can Pot}, \emph{Beat Block Hammer}, \emph{Place Empty Cup}, \emph{Lift Pot}) run for 4,000 steps, \emph{Place Can Basket} and \emph{Stack Blocks Two} for 6,000, and \emph{Handover Block} for 8,000. For $25\%$ HG-DAgger, which excludes negative frames, schedules end at 4,000 steps on \emph{Stack Blocks Two} and 6,000 steps on \emph{Handover Block} (up to 14,000 steps at $p_{\mathrm{teleop}}=100\%$). \Cref{tab:policy-settings} summarizes the optimization settings.

\begin{table}[t]
\centering\footnotesize
\setlength{\tabcolsep}{3.5pt}
\caption{Policy optimization settings for physical and simulation post-training. All runs initialize from pretrained $\pi_{0.5}$ and use AdamW with effective batch size 128.}
\label{tab:policy-settings}
\begin{tabular}{@{}lcc@{}}
\toprule
Setting & Real world & Simulation \\
\midrule
Optimizer steps & 8,000 & 4k--8k (up to 14k at 100\% teleop) \\
Warmup steps & 1,000 & 1,000 \\
Peak learning rate & $2.5\times10^{-5}$ & $2.5\times10^{-5}$ \\
Final learning rate & $2.5\times10^{-6}$ & $2.5\times10^{-6}$ \\
Cosine decay & 20,000$^\dagger$ & $2.5\times$ step cap$^\dagger$ \\
Label dropout ($p$) & 0.3 & 0.3 \\
\bottomrule
\end{tabular}

\vspace{2pt}
\begin{minipage}{\linewidth}
\centering\scriptsize
$^\dagger$Applies to \method{} and HG-DAgger. RECAP policy training uses fixed 10,000 decay steps.
\end{minipage}
\end{table}

% !TeX root = ../main.tex
\section{Action generation and execution}
\label{app:execution}

Action generation starts from Gaussian noise in normalized action space and integrates the velocity field from $t=1$ to $t=0$ via 10-step explicit Euler integration ($\Delta t = 0.1$) in both simulation and physical deployment. At each Euler step, the positive and reference branches evaluate the identical intermediate tensor $\mathbf x_t$, flow time $t$, observation $\mathbf o$, and instruction $\ell$, combining velocities via~\Cref{eq:cfg-guidance}. At $\beta=1$, only the positive branch ($I=1$) is evaluated.

After integration, the predicted 50-step chunk is unnormalized and mapped to robot commands: 14-dimensional absolute joint targets (integrated from predicted joint deltas) in simulation, and 20-dimensional end-effector commands on the physical dual-arm platform. In simulation, all policies are evaluated on 200 canonical held-out scenes per task (1,400 matched scenes) using $r=-$ as primary, with evaluated checkpoints per task listed in~\Cref{tab:selected-steps} (\Cref{app:sim-evaluation}). Physical evaluations deploy 8,000-step checkpoints under 10-step Euler integration at fixed $\beta=2.0$ ($r=-$ for \method{} and native $r=\varnothing$ for RECAP).

On physical hardware, all three tasks run through an asynchronous chunk-smoothing controller following $\chi_0$~\cite{yu2026kai0}. The policy requests 50-step chunks at 3\,Hz while the low-level controller publishes commands at 30\,Hz. To compensate for inference latency, the controller discards up to the first 4 steps of each newly predicted chunk. It then linearly interpolates buffered actions with the new chunk across their overlap (including gripper commands) and appends the remaining tail without waiting for the previous buffer to drain.

% !TeX root = ../main.tex
\section{Proofs for conditional guidance theory}
\label{app:recap-derivation}

We provide concise proofs of~\Cref{prop:guidance-improvement}, the flow-matching velocity equivalence in~\Cref{eq:velocity-equivalence}, the branch-point headroom ceiling in~\Cref{eq:bad-mode-ceiling}, and the velocity-error identity in~\Cref{eq:velocity-error}.

\paragraph{Conditional mixture and unified posterior.}
Fix a nonterminal branch state $\mathbf o$ where both $\mathcal D^+$ and $\mathcal D^-$ have support (identifying $\mathbf o$ with the Markov state, including the decision index). Let $\mu_+(\mathbf o), \mu_-(\mathbf o) > 0$ be the pre-dropout training masses of $\mathcal D^+$ and $\mathcal D^-$ at $\mathbf o$, with positive-source prior $\rho(\mathbf o)=\mu_+(\mathbf o)/(\mu_+(\mathbf o)+\mu_-(\mathbf o))\in(0,1)$. On all reachable states, $\rho(\mathbf o)>0$ ensures $\pi_+=p_+$ is well defined. At non-branch states ($\rho(\mathbf o)=1$), $p_\varnothing=p_+$ automatically preserves $\widetilde\pi_{\beta,\varnothing}=\pi_+$, and our idealized analysis likewise sets $\widetilde\pi_{\beta,-}(\cdot|\mathbf o)=\pi_+(\cdot|\mathbf o)$ (contributing zero advantage difference in~\Cref{eq:prop-perf-diff}), whereas deployed constant-$\beta$ negative guidance relies on neural generalization. Because \method{} omits unlabeled nominal rollouts, every positive and negative sample drops its indicator independently with probability $p\in(0,1)$. The unconditional branch therefore targets
\begin{linenomath}
$$
\begin{aligned}
p_\varnothing(\mathbf a|\mathbf o)
&=\frac{p \mu_+(\mathbf o) p_+(\mathbf a|\mathbf o) + p \mu_-(\mathbf o) p_-(\mathbf a|\mathbf o)}{p(\mu_+(\mathbf o)+\mu_-(\mathbf o))}\\
&=\rho(\mathbf o)\,p_+(\mathbf a|\mathbf o) + (1-\rho(\mathbf o))\,p_-(\mathbf a|\mathbf o).
\end{aligned}
$$
\end{linenomath}
Notice that $p$ cancels identically (any $p\in[0,1)$ suffices for $r=-$, while $r=\varnothing$ requires $p\in(0,1)$). Conditioning on pre-dropout labeled membership ($I\neq\varnothing$), let $\eta(\mathbf a,\mathbf o)=\mathbb P(I=1\mid \mathbf a,\mathbf o,I\neq\varnothing)=\rho(\mathbf o)p_+(\mathbf a|\mathbf o)/p_\varnothing(\mathbf a|\mathbf o)$. Bayes' rule directly yields~\Cref{eq:label-ratios}. Both references are nondecreasing functions of the same posterior $\eta$:
\begin{linenomath}
$$
\begin{aligned}
w_-(\mathbf a,\mathbf o)&=\left[\frac{1-\rho(\mathbf o)}{\rho(\mathbf o)}\frac{\eta}{1-\eta}\right]^{\beta-1},\\
w_\varnothing(\mathbf a,\mathbf o)&=\left[\frac{\eta}{\rho(\mathbf o)}\right]^{\beta-1}.
\end{aligned}
$$
\end{linenomath}

\paragraph{Proof of~\Cref{prop:guidance-improvement}.}
Consider a finite-horizon MDP with $T\ge 1$ chunk decisions, bounded rewards (hence $|A^+(\mathbf o,\mathbf a)|\le A_{\max}<\infty$), discount $\gamma\in[0,1]$, normalization constant $C_T=\sum_{k=0}^{T-1}\gamma^k>0$, and occupancy $d^\pi(B)=\frac{1}{C_T}\sum_{k=0}^{T-1}\gamma^k\Pr_\pi(\mathbf o_k\in B)$. By Jensen's inequality applied to $x\mapsto x^\beta$ ($\beta\ge 1$) under $p_r$, whenever $p_+\ll p_r$ the normalizer automatically satisfies
\begin{linenomath}
$$
\begin{aligned}
Z_r(\mathbf o)
&= \mathbb E_{\pi_+}[w_r]
= \mathbb E_{p_r}\!\left[\left(\frac{p_+}{p_r}\right)^\beta\right] \\
&\ge \left(\mathbb E_{p_r}\!\left[\frac{p_+}{p_r}\right]\right)^\beta = 1 > 0.
\end{aligned}
$$
\end{linenomath}
For $r=\varnothing$, $p_+/p_\varnothing\le 1/\rho(\mathbf o)$ guarantees $p_+\ll p_\varnothing$ and $Z_\varnothing(\mathbf o)\le \rho(\mathbf o)^{-(\beta-1)}<\infty$ automatically. For $r=-$, $\eta=g_{\mathbf o}(A^+)\in(0,1)$ implies $p_+\ll p_-$, and finiteness of $Z_-(\mathbf o)$ together with $|A^+|\le A_{\max}$ ensures $A^+ w_-\in L^1(\pi_+)$ without requiring bounded density ratios.

Following CFGRL's monotone-reweighting proof~\cite{frans2025cfgrl}, write $X=A^+(\mathbf o,\mathbf a)$ for $\mathbf a\sim\pi_+(\cdot|\mathbf o)$ and let $w_r(X)$ be the induced nondecreasing weight. Since $\mathbb E_{\pi_+}[X]=0$, letting $X'$ be an independent copy of $X$ gives
\begin{equation}
\begin{aligned}
&\mathbb E_{\widetilde\pi_{\beta,r}}[A^+(\mathbf o,\cdot)]
=\frac{\operatorname{Cov}_{\pi_+}(X,w_r(X))}{Z_r(\mathbf o)} \\
&\quad=\frac{\mathbb E[(X\!-\!X')(w_r(X)\!-\!w_r(X'))]}{2\,Z_r(\mathbf o)}\ge 0.
\end{aligned}
\label{eq:prop-cov-nonneg}
\end{equation}
Applying the finite-horizon performance-difference identity yields
\begin{align}
J(\widetilde\pi_{\beta,r})-J(\pi_+)
&= C_T\,\mathbb E_{\mathbf o\sim d^{\widetilde\pi_{\beta,r}}}
\!\mathbb E_{\widetilde\pi_{\beta,r}(\cdot|\mathbf o)}[A^+(\mathbf o,\mathbf a)] \nonumber\\
&\ge 0.
\label{eq:prop-perf-diff}
\end{align}

For the per-state reference ordering, observe from~\Cref{eq:label-ratios} that $w_-/w_\varnothing=(1-\rho(\mathbf o))^{\beta-1}(1-\eta)^{-(\beta-1)}$, so $\widetilde\pi_{\beta,-}(\mathbf a|\mathbf o)\propto \widetilde\pi_{\beta,\varnothing}(\mathbf a|\mathbf o)\cdot (1-\eta)^{-(\beta-1)}$. Because $g_{\mathbf o}$ is nondecreasing, $(1-\eta)^{-(\beta-1)}$ is nondecreasing in $A^+$ and integrable under $\widetilde\pi_{\beta,\varnothing}$ whenever $Z_-(\mathbf o)<\infty$. Applying the same covariance inequality to $\widetilde\pi_{\beta,\varnothing}$ yields $\mathbb E_{\widetilde\pi_{\beta,-}}[A^+(\mathbf o,\cdot)]-\mathbb E_{\widetilde\pi_{\beta,\varnothing}}[A^+(\mathbf o,\cdot)]\ge 0$. Note that this ordering holds per state and does not imply $J(\widetilde\pi_{\beta,-})\ge J(\widetilde\pi_{\beta,\varnothing})$, because $d^{\widetilde\pi}$ in~\Cref{eq:prop-perf-diff} changes with $r$.\hfill$\square$

\paragraph{Proof of population flow-matching velocity equivalence (\Cref{eq:velocity-equivalence}).}
Fix a branch state $\mathbf o$ with $\rho(\mathbf o)\in(0,1)$. At the population optimum, let $p_t(\mathbf x_t|\mathbf a)$ be any shared conditional probability path with conditional velocity $\mathbf u_t(\mathbf x_t|\mathbf a)$. By linearity of the marginalization integral, the conditional mixture in~\Cref{eq:method-unconditional-mixture} gives $p_t^\varnothing(\mathbf x_t|\mathbf o)=\rho(\mathbf o)p_t^+(\mathbf x_t|\mathbf o)+(1-\rho(\mathbf o))p_t^-(\mathbf x_t|\mathbf o)$. The population flow-matching velocity for any branch $k\in\{+,-,\varnothing\}$ is $\mathbf v_k(\mathbf x_t,t|\mathbf o)=\mathbb E_{p_k(\mathbf a|\mathbf x_t,\mathbf o)}[\mathbf u_t(\mathbf x_t|\mathbf a)]$. Expanding the unconditional expectation by the law of total expectation over pre-dropout $I\in\{0,1\}$ gives
\begin{linenomath}
$$
\mathbf v_\varnothing(\mathbf x_t,t|\mathbf o)
=\eta_t\,\mathbf v_+(\mathbf x_t,t|\mathbf o) + (1-\eta_t)\,\mathbf v_-(\mathbf x_t,t|\mathbf o),
$$
\end{linenomath}
where $\eta_t(\mathbf x_t,\mathbf o)=\mathbb P(I=1\mid \mathbf x_t,t,\mathbf o,I\neq\varnothing)=\rho(\mathbf o)p_t^+(\mathbf x_t|\mathbf o)/p_t^\varnothing(\mathbf x_t|\mathbf o)\in[0,1]$. Therefore
\begin{linenomath}
$$
\mathbf v_+-\mathbf v_\varnothing=(1-\eta_t)(\mathbf v_+-\mathbf v_-),
$$
\end{linenomath}
and substituting into~\Cref{eq:cfg-guidance} gives $\mathbf v_{\mathrm{cfg}}^\varnothing(\beta)=\mathbf v_++(\beta-1)(1-\eta_t)(\mathbf v_+-\mathbf v_-)=\mathbf v_{\mathrm{cfg}}^-(\beta_{\mathrm{eff}})$ with $\beta_{\mathrm{eff}}=1+(\beta-1)(1-\eta_t)\in[1,\beta]$. Near the noise end ($t\to 1$), $p_t^+\approx p_t^-$ so $\eta_t\to\rho(\mathbf o)$. Near the data end ($t\to 0$), $\eta_t\to\eta$.\hfill$\square$

\paragraph{Proof of headroom ceiling (\Cref{eq:bad-mode-ceiling}) and error decomposition (\Cref{eq:velocity-error}).}
Fix any state $\mathbf o$ and any base policy $\pi_+$ (population $p_+$ or learned $\widehat\pi_+$), and partition $\mathcal A=\mathcal G\sqcup\mathcal B$ with $m=\pi_+(\mathcal B|\mathbf o)$. Let $Q^*=\operatorname{ess\,sup}_{\pi_+(\cdot|\mathbf o)} Q^{\pi_+}(\mathbf o,\cdot)$, $\epsilon=Q^*-\mathbb E_{\pi_+}[Q^{\pi_+}|\mathcal G]$, and $\Delta=Q^*-\mathbb E_{\pi_+}[Q^{\pi_+}|\mathcal B]$. Then $V^{\pi_+}(\mathbf o)=(1-m)(Q^*-\epsilon)+m(Q^*-\Delta)=Q^*-(1-m)\epsilon-m\Delta$. Because any $\widetilde\pi\ll\pi_+$ satisfies $\mathbb E_{\widetilde\pi}[Q^{\pi_+}]\le Q^*$, subtracting $V^{\pi_+}(\mathbf o)$ yields
\begin{linenomath}
$$
\begin{aligned}
\mathbb E_{\widetilde\pi}[A^+(\mathbf o,\cdot)]
&=\mathbb E_{\widetilde\pi}[Q^{\pi_+}(\mathbf o,\cdot)] - V^{\pi_+}(\mathbf o) \\
&\le m\,\Delta + (1-m)\,\epsilon,
\end{aligned}
$$
\end{linenomath}
which holds for all $\beta\ge 1$ and $r\in\{\varnothing,-\}$ without monotonicity assumptions. In the binary case where $Q^{\pi_+}(\mathbf o,\mathbf a)\in\{Q^*, Q^*-\Delta\}$ $\pi_+(\cdot|\mathbf o)$-a.e.\ ($\epsilon=0$), $\mathbb E_{\widetilde\pi}[Q^{\pi_+}]=Q^*-\widetilde m\Delta$, giving $\mathbb E_{\widetilde\pi}[A^+]=\Delta(m-\widetilde m)\le \Delta m$. Finally, substituting $\widehat{\mathbf v}_+=\mathbf v_++\mathbf e_+$ and $\widehat{\mathbf v}_r=\mathbf v_r+\mathbf e_r$ into~\Cref{eq:cfg-guidance} gives $\widehat{\mathbf v}_{\mathrm{cfg}}-\mathbf v_{\mathrm{cfg}}=\mathbf e_++(\beta-1)(\mathbf e_+-\mathbf e_r)$.\hfill$\square$

\paragraph{Scope.}
\Cref{prop:guidance-improvement} governs the idealized product policy $\widetilde\pi_{\beta,r}$ on reachable states with $\rho(\mathbf o)>0$ (setting $\widetilde\pi_{\beta,-}=\pi_+$ at $\rho(\mathbf o)=1$). Practical linear velocity guidance approximates this distribution, and~\Cref{tab:reference-ablation,fig:theory-diag} test both reference stability and velocity-space collinearity directly. Neither~\Cref{prop:guidance-improvement} nor~\Cref{eq:bad-mode-ceiling} models joint-training representation effects at $\beta=1$ or neural finite-sample convergence rates.

% !TeX root = ../main.tex
\section{Baseline learning details and RECAP audit}
\label{app:baselines}

This section specifies the SFT, HG-DAgger, and full-trajectory RECAP baselines compared against \method{} under identical source interaction pools.

\subsection{SFT and HG-DAgger}
SFT trains on the initial demonstrations (50 per task in simulation, 100 on hardware) and initializes autonomous deployment. At each teleoperation budget $p_{\mathrm{teleop}}\in\{0\%,25\%,100\%\}$, HG-DAgger aggregates the retained expert corrections with the initial demonstrations and optimizes the same flow-matching action loss, excluding all autonomous rollout frames. At $p_{\mathrm{teleop}}=0\%$, HG-DAgger reduces identically to SFT.

\subsection{Full-trajectory RECAP}
Following RECAP~\cite{amin2025pi06star}, our simulation baseline trains both its value critic and its conditional policy across all frames of all trajectories retained in the single-round pool: initial demonstrations, successful expert corrections, and failed autonomous rollouts. Under this failure-focused simulation protocol, successful autonomous deployment rollouts are excluded from training for all methods (original $\pi^*_{0.6}$ RECAP also ingests successful autonomous rollouts). RECAP computes action normalization statistics natively over its full-trajectory training pool. The same full-trajectory RECAP baseline is applied on physical hardware over the shared mixed interaction pool (\Cref{tab:real-results}).

\paragraph{Outcome-based value learning.}
For a trajectory ending at step $T$ with maximum allowed horizon $T_{\max}$, rewards are
\begin{linenomath}
$$
r_t=\begin{cases}
0, & t=T\text{ and the task succeeds},\\
-T_{\max}, & t=T\text{ and the task fails},\\
-1, & \text{otherwise}.
\end{cases}
$$
\end{linenomath}
Define $R_t=\sum_{t'=t}^{T}r_{t'}$ and scale $D=|\min_{e,t}R_{e,t}|$ over the full value-training dataset, giving normalized targets $y_t=\operatorname{clip}(R_t/D,-1,0)$. The value critic uses a SigLIP So400m/14 vision encoder and Gemma~3~270M language backbone with a 201-atom categorical head over $[-1,0]$, trained as a single-fold critic on the full value-training pool (\Cref{tab:value-settings}).

\paragraph{Advantage labeling and conditioning.}
Using normalized rewards $\widetilde r_t=r_t/D$ and predicted values from the single-fold critic (without low-pass filtering), $N$-step TD advantages ($N=H=50$) are computed via~\Cref{eq:recap-advantage}. Initial demonstrations and expert-correction segments receive $I=1$, while autonomous rollout frames (including pre-intervention prefixes in corrected episodes and failed rollouts) receive $I=1$ if $\widehat A_t^{(N)}\ge\tau_{\mathrm{adv}}$ and $I=0$ otherwise. The threshold $\tau_{\mathrm{adv}}$ is calibrated per task targeting a 30\% positive fraction. During policy training, indicators drop to $I=\varnothing$ with probability $p_{\mathrm{drop,R}}=0.3$.

\begin{table}[t]
\centering\small
\caption{RECAP value-model training settings (single-fold critic).}
\label{tab:value-settings}
\begin{tabular}{@{}lc@{}}
\toprule
Setting & Value \\
\midrule
Optimizer & AdamW \\
Optimizer steps & 1,000 (sim) / 1,500 (real) \\
Effective batch size & 256 \\
Seed / EMA & 42 / None \\
Warmup steps & 100 \\
Peak / final learning rate & $5\times10^{-5}$ / $10^{-6}$ \\
Schedule after warmup & Cosine \\
Weight decay / gradient-norm clip & $10^{-5}$ / 1 \\
Value-head learning-rate multiplier & 2 \\
\bottomrule
\end{tabular}
\end{table}

\subsection{Audit of RECAP advantage labels}
To inspect RECAP's behavior at $p_{\mathrm{teleop}}=25\%$, we audited its advantage-labeling logs and inference variants (\Cref{tab:recap-audit}):
\begin{itemize}
  \item \textbf{Reference invariance:} Evaluating the exact same RECAP checkpoints under $r=\varnothing$ and $r=-$ at $\beta=2.0$ yields an exact tie across 1,400 scenes (982 vs.\ 982, +100/$-$100, exact McNemar $p=1.000$).
  \item \textbf{Flat $\beta$ response:} Sweeping all five scales $\beta\in\{1.0,1.5,2.0,2.5,3.0\}$ yields 984, 966, 982, 975, and 971 total successes (none exceeding 70.29\%, and $\beta=1\to 2$ gives $p=0.939$). Spot checks with alternative conditioning flags on \emph{Place Can Basket} (155 at $\beta=2.0$) and \emph{Move Can Pot} (126/121 at $\beta=1.0/2.0$) confirm consistent behavior.
  \item \textbf{Positive-class contamination across tasks:} Frame-exact auditing (\Cref{tab:recap-audit}) shows that 34.6\%--51.6\% of RECAP's $I=1$ frames come from failed rollouts across all seven tasks (17.6\%--39.8\% from post-$t_b$ failure segments). On \emph{Handover Block}, positive trajectories total 39,053 of 183,053 frames (21.3\%) while failed rollouts occupy 144,000 frames (78.7\%). In total, 42.0\% of all frames (76,797, with $\tau_{\mathrm{adv}}=0.0043$) receive $I=1$, combining 37,135 frames from positive trajectories with 39,662 from failed rollouts. Thus 51.6\% of RECAP's positive pool (including 30,568 post-$t_b$ failure frames, 39.8\%) comes from failed rollouts, dropping base success to 28.5\% at $\beta=1.0$. Structurally, once a rollout enters a doomed post-$t_b$ failure region, the terminal penalty cancels in $\widehat V(\mathbf o_{t+N})-\widehat V(\mathbf o_t)$, leaving near-zero $N$-step TD advantage ($\mathbb E_\pi[A^\pi(\mathbf o,\cdot)]=0$) that leaks into $I=1$ under global quantile thresholding.
\end{itemize}

\begin{table}[t]
\centering\scriptsize
\setlength{\tabcolsep}{1.8pt}
\caption{Frame-exact audit of full-trajectory RECAP advantage labels at $p_{\mathrm{teleop}}=25\%$ (100\% neg). \emph{Fail in $I=1$} reports all failed-rollout frames labeled $I=1$ (\% of $I=1$), and \emph{Post-$t_b$} isolates true failure frames at or after $t_b$.}
\label{tab:recap-audit}
\begin{tabular}{@{}lrrrr@{}}
\toprule
Task & Frames & $I=1$ (\%) & Fail in $I=1$ (\%) & Post-$t_b$ (\%) \\
\midrule
Place Can Basket & 94,384 & 45,195 (47.9) & 17,025 (37.7) & 12,159 (26.9) \\
Move Can Pot & 60,646 & 25,486 (42.0) & 8,840 (34.7) & 5,513 (21.6) \\
Beat Block Hammer & 40,602 & 17,989 (44.3) & 6,227 (34.6) & 3,174 (17.6) \\
Place Empty Cup & 53,581 & 26,833 (50.1) & 9,372 (34.9) & 6,625 (24.7) \\
Stack Blocks Two & 91,721 & 48,834 (53.2) & 17,599 (36.0) & 15,197 (31.1) \\
Lift Pot & 40,210 & 19,646 (48.9) & 6,854 (34.9) & 6,058 (30.8) \\
Handover Block & 183,053 & 76,797 (42.0) & 39,662 (51.6) & 30,568 (39.8) \\
\bottomrule
\end{tabular}
\end{table}

% !TeX root = ../main.tex
\section{Simulation evaluation, sensitivity, and offline diagnostics}
\label{app:sim-evaluation}

\paragraph{Evaluation protocol and paired statistics.}
All simulation evaluations use the same 200 canonical held-out environment seeds per task (1,400 matched scenes across seven tasks), with one rollout per scene. At each replanning step, conditional and reference predictions share initial Gaussian noise of shape $50\times32$ seeded deterministically by the environment seed and replanning index. Evaluated checkpoints per task are listed in~\Cref{tab:selected-steps}, and at $p_{\mathrm{teleop}}=25\%$ \Cref{tab:sim-results,tab:neg-pool-ablation,tab:reference-ablation} share the exact same seven \method{} checkpoints. All statistical comparisons in~\Cref{sec:experiments} use exact two-sided paired McNemar tests computed directly from matched per-scene binary outcomes.

\begin{table*}[t]
\centering\scriptsize
\setlength{\tabcolsep}{3.8pt}
\caption{Evaluated simulation checkpoints per task (in thousands of optimizer steps). SFT (0\%) matches or exceeds 0\% \method{} steps on every task. At $p_{\mathrm{teleop}}=25\%$, HG-DAgger, RECAP, and \method{} (100\% neg, shared across~\Cref{tab:sim-results,tab:neg-pool-ablation,tab:reference-ablation}) use the listed scheduled checkpoints (HG-DAgger ends at 4k on \emph{Stack Blocks Two} and 6k on \emph{Handover Block}).}
\label{tab:selected-steps}
\begin{tabular}{@{}lccccccc@{}}
\toprule
Task & SFT (0\%) & 0\% CFG & 25\% HG & 25\% RECAP \& CFG & 25\% CFG (25\% neg) & 100\% HG & 100\% CFG \\
\midrule
Place Can Basket & 6k & 4k & 6k$^\dagger$ & 6k & 2k & 8k & 6k \\
Move Can Pot & 4k & 3k & 4k & 4k & 4k & 3k & 4k \\
Beat Block Hammer & 4k & 4k & 4k & 4k & 3k & 4k & 4k \\
Place Empty Cup & 4k & 2k & 4k & 4k & 2k & 4k & 4k \\
Stack Blocks Two & 4k & 2k & 4k & 6k & 2k & 4k & 10k \\
Lift Pot & 4k & 2k & 4k & 4k & 4k & 3k & 3k \\
Handover Block & 6k & 4k & 6k & 8k & 8k$^\ddagger$ & 14k & 14k \\
\bottomrule
\end{tabular}

\vspace{3pt}
\begin{minipage}{0.94\textwidth}
\centering\scriptsize
$^\dagger$Replacing \emph{Place Can Basket} HG-DAgger with its earlier 4k checkpoint (149/200 vs.\ 131/200 at 6k) gives 73.07\% (1,023/1,400), where fixed-$\beta=2.0$ \method{} (78.14\%) still leads by +5.07pp ($p=2.79\times10^{-4}$).
$^\ddagger$All four \method{} points in~\Cref{fig:neg-pool-inverted-u} (23, 45, 90, and 180 failures) are evaluated at the aligned 8k checkpoint.
\end{minipage}
\end{table*}

\paragraph{Guidance-scale sensitivity.}
At $p_{\mathrm{teleop}}=25\%$ (\Cref{tab:selected-steps} checkpoints), we sweep $\beta\in\{1.0,1.5,2.0,2.5,3.0\}$ symmetrically for both RECAP and \method{} (\Cref{tab:beta-grid-sensitivity}). Each of the five tested $\beta$ values for \method{} (74.79\%--78.14\%) outperforms both HG-DAgger (71.79\%, and 73.07\% with the earlier 4k \emph{Place Can Basket} checkpoint) and every tested $\beta$ of RECAP (peak 70.29\% at $\beta=1.0$). Leave-one-task-out selection across all seven folds consistently selects global $\beta^*=2.0$ (1,094/1,400, 78.14\%), with pure CFG ($\beta=1.0\to 2.0$) adding +36 episodes (+2.57pp, $p=0.0165$, 5 wins, 2 ties, 0 losses across tasks).

\begin{table}[t]
\centering\scriptsize
\setlength{\tabcolsep}{2.5pt}
\caption{Full 5-level $\beta$ sweep (total successes / 1,400 and \%) at $p_{\mathrm{teleop}}=25\%$ (\Cref{tab:selected-steps} checkpoints) on the 200 canonical held-out scenes per task. Best-5 selects the best-scoring $\beta$ per task on the test scenes (oracle upper bound). Main benchmark entries in~\Cref{tab:sim-results} use fixed global $\beta=2.0$.}
\label{tab:beta-grid-sensitivity}
\begin{tabular}{@{}lcccccc@{}}
\toprule
Method & 1.0 & 1.5 & 2.0 & 2.5 & 3.0 & Best-5 \\
\midrule
RECAP & 984 & 966 & 982 & 975 & 971 & 1,001 \\
 & (70.29) & (69.00) & (70.14) & (69.64) & (69.36) & (71.50) \\
\method{} & 1,058 & 1,047 & \textbf{1,094} & 1,063 & 1,073 & \textbf{1,107} \\
 & (75.57) & (74.79) & \textbf{(78.14)} & (75.93) & (76.64) & \textbf{(79.07)} \\
\bottomrule
\end{tabular}
\end{table}

\paragraph{Per-task branch-point bad-mode residual $m(\pi_+)$ of positive-only baselines.}
\Cref{tab:m-pi-21} lists all 21 measurements of $m(\pi_+)$ for the positive-only baselines (SFT at 0\%, HG-DAgger at 25\% and 100\%) across the seven tasks and three teleoperation budgets. Both~\Cref{tab:m-pi-21} and~\Cref{tab:offline-m-regimes} evaluate on the identical fixed set of paired branch states $\mathbf o_b$ per task using $K=16$ independent samples of horizon $H=50$. At every budget (including 0\%, where corrections are excluded from training), the two Voronoi prototypes are the autonomous deviation $\mathbf a_b^-$ and the corresponding expert correction $\mathbf a_b^{\mathrm{corr}}$ from the nested 100\%-teleoperation pool. Every positive-only baseline decreases strictly monotonically across budgets (7-task mean $0.881\to 0.374\to 0.010$, roughly $90\times$). Importantly, $m(\pi_+)$ is a within-policy headroom diagnostic for test-time reweighting ($\beta=1\to 2$ on a fixed checkpoint). It does not predict closed-loop success across different training objectives (for example, joint-trained \method{} at $\beta=1$ can exhibit higher offline $m$ than SFT or HG-DAgger while achieving higher closed-loop success).

\begin{table}[t]
\centering\footnotesize
\setlength{\tabcolsep}{5pt}
\caption{Per-task branch-point bad-mode residual $m(\pi_+)$ of positive-only baselines (SFT / HG-DAgger) across all 7 tasks and 3 teleoperation budgets ($K=16$, $H=50$).}
\label{tab:m-pi-21}
\begin{tabular}{@{}lrrr@{}}
\toprule
Task & 0\% (SFT) & 25\% (HG) & 100\% (HG) \\
\midrule
Stack Blocks Two & 0.976 & 0.542 & 0.013 \\
Place Can Basket & 0.933 & 0.435 & 0.000 \\
Move Can Pot & 0.787 & 0.388 & 0.031 \\
Place Empty Cup & 0.901 & 0.369 & 0.023 \\
Beat Block Hammer & 0.621 & 0.326 & 0.000 \\
Lift Pot & 0.979 & 0.290 & 0.000 \\
Handover Block & 0.968 & 0.267 & 0.000 \\
\midrule
7-Task mean & \textbf{0.881} & \textbf{0.374} & \textbf{0.010} \\
\bottomrule
\end{tabular}
\end{table}

\begin{figure*}[t]
  \centering
  \includegraphics[width=0.96\textwidth]{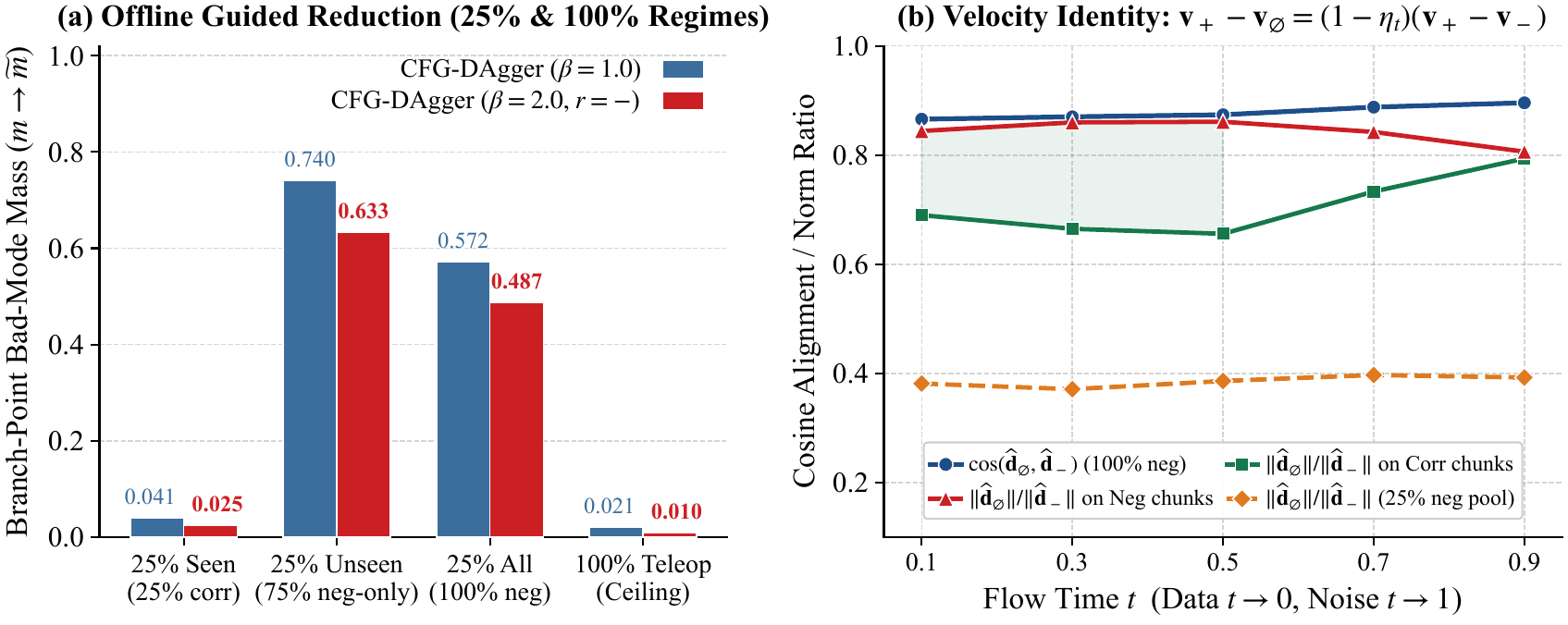}
  \caption{Offline verification of~\Cref{eq:velocity-equivalence,eq:bad-mode-ceiling} on trained \method{} checkpoints (7-task mean; this figure plots 21 of the 28 checkpoints, with 0\% teleoperation in~\Cref{tab:offline-m-regimes}). (a) Branch-point bad-mode reduction ($m\to\widetilde m$ at $\beta=2.0$, $r=-$) across the 25\% (100\% neg) and 100\% regimes (14 checkpoints). At $25\%$ teleoperation, CFG achieves a $6.7\times$ larger absolute reduction ($-0.107$ vs.\ $-0.016$; 14\% vs.\ 39\% relative drop) on \emph{unseen} branch states lacking corrections. At $100\%$, $m$ starts at 0.021 and leaves minimal covered-branch headroom ($-0.011$). (b) Direct test of~\Cref{eq:velocity-equivalence} on the 14 checkpoints at $p_{\mathrm{teleop}}=25\%$ (100\% vs.\ 25\% neg), comparing empirical $\widehat{\mathbf d}_r=\widehat{\mathbf v}_+-\widehat{\mathbf v}_r$ against population $\mathbf d_r=\mathbf v_+-\mathbf v_r$ where $\|\mathbf d_\varnothing\|/\|\mathbf d_-\|=1-\eta_t=\mathbb P(I=0\mid\mathbf x_t,t,\mathbf o,I\neq\varnothing)$. Empirically, $\cos\in[0.866,0.896]$ across $t$. The shaded band ($t\le 0.5$) highlights data-side separation between failure and correction chunks before the ratio converges near noise ($t=0.9$) and halves under the 25\% negative pool.}
  \label{fig:theory-diag}
\end{figure*}

\paragraph{Full 28-checkpoint offline diagnostic tables.}
\Cref{fig:theory-diag,tab:offline-m-regimes,tab:offline-velocity-id} summarize the 28-checkpoint offline theory diagnostics evaluated directly on trained \method{} policies (four regimes $\times$ seven tasks in~\Cref{tab:offline-m-regimes}) using the identical branch states $\mathbf o_b$ and prototypes $(\mathbf a_b^-, \mathbf a_b^{\mathrm{corr}})$ from~\Cref{tab:m-pi-21}. Because $\mathbf a_b^-$ at $\mathbf o_b$ enters $\mathcal D^-$ during \method{} training (unlike SFT and HG-DAgger), 0\% \method{} shows $m(1)=1.000$ vs.\ SFT's $0.881$ on identical $\mathcal D^+$, and $m$ stays at $1.000\to 1.000$. This confirms that $0\%$ closed-loop gains arise mainly from $\beta=1$ joint-training regularization. At $25\%$ teleoperation (100\% neg), neural generalization from seen corrections seeds roughly 26\% positive support ($1-0.740$) on unseen branch states. This yields a $6.7\times$ larger absolute reduction on unseen branches ($-0.107$, $0.740\to 0.633$, 14\% relative) than on seen branches ($-0.016$, $0.041\to 0.025$, 39\% relative from a low floor). Overall $m(1)=0.572$ reflects the exact per-task seen shares (22.2\%--25.7\%). At $100\%$ teleoperation, $m$ starts at $0.021$ and drops by only $-0.011$ (consistent with~\Cref{eq:bad-mode-ceiling}). On the 14 checkpoints at $p_{\mathrm{teleop}}=25\%$ (\Cref{tab:offline-velocity-id}), defining population $\mathbf d_r=\mathbf v_+-\mathbf v_r$ and empirical $\widehat{\mathbf d}_r=\widehat{\mathbf v}_+-\widehat{\mathbf v}_r$,~\Cref{eq:velocity-equivalence} predicts collinear contrasts with norm ratio $1-\eta_t=\mathbb P(I=0\mid\mathbf x_t,t,\mathbf o,I\neq\varnothing)$. Learned contrasts match this structure, showing high cosine alignment across $t$ and a higher norm ratio on failure than correction chunks near data ($t\le 0.5$). The ratio converges near noise ($t=0.9$) to $\approx 0.80$ at 100\% neg and halves to $\approx 0.39$ at 25\% neg.

\begin{table}[t]
\centering\scriptsize
\setlength{\tabcolsep}{2.2pt}
\caption{Offline guided bad-mode reduction ($m(\beta=1)\to\widetilde m(\beta=2)$, 7-task mean across all 28 regime checkpoints) under $r=-$ and $r=\varnothing$. Deltas are computed from unrounded 7-task means, and $m(1)$ evaluates trained \method{} at $\beta=1$, distinct from the SFT/HG-DAgger baselines in~\Cref{tab:m-pi-21}.}
\label{tab:offline-m-regimes}
\begin{tabular}{@{}lcccc@{}}
\toprule
Regime & $m(1)$ & $\widetilde m_-(2)$ ($\Delta$) & $\widetilde m_\varnothing(2)$ ($\Delta$) & Unseen $\Delta_-$ \\
\midrule
0\% corr / 100\% neg & 1.000 & 1.000 (+0.000) & 1.000 (+0.000) & +0.000 \\
25\% corr / 100\% neg & 0.572 & \textbf{0.487} ($-$0.085) & 0.492 ($-$0.080) & \textbf{$-$0.107} \\
25\% corr / 25\% neg & 0.497 & \textbf{0.419} ($-$0.078) & 0.464 ($-$0.033) & $-$0.091 \\
100\% corr / 100\% neg & 0.021 & 0.010 ($-$0.011) & 0.015 ($-$0.007) & -- \\
\bottomrule
\end{tabular}
\end{table}

\begin{table}[t]
\centering\scriptsize
\setlength{\tabcolsep}{2.2pt}
\caption{Offline verification of~\Cref{eq:velocity-equivalence} across flow time $t$ on the 14 checkpoints at $p_{\mathrm{teleop}}=25\%$ (7-task mean; $t=0.1$ near data, $t=0.9$ near noise). The first three columns evaluate the 100\% neg checkpoints (50/50 over correction and negative branch chunks), and the last column evaluates the 25\% neg checkpoints, comparing $\widehat{\mathbf d}_\varnothing=\widehat{\mathbf v}_+-\widehat{\mathbf v}_\varnothing$ and $\widehat{\mathbf d}_-=\widehat{\mathbf v}_+-\widehat{\mathbf v}_-$ against population $\mathbf d_r=\mathbf v_+-\mathbf v_r$.}
\label{tab:offline-velocity-id}
\begin{tabular}{@{}rcccc@{}}
\toprule
$t$ & $\cos(\widehat{\mathbf d}_\varnothing,\widehat{\mathbf d}_-)$ & $\|\widehat{\mathbf d}_\varnothing\|/\|\widehat{\mathbf d}_-\|$ & Corr / Neg ratio & 25\% Neg ratio \\
\midrule
0.1 & 0.8659 & 0.7671 & 0.6900 / 0.8443 & 0.3816 \\
0.3 & 0.8703 & 0.7625 & 0.6650 / 0.8600 & 0.3712 \\
0.5 & 0.8740 & 0.7586 & 0.6559 / 0.8612 & 0.3862 \\
0.7 & 0.8880 & 0.7879 & 0.7333 / 0.8425 & 0.3972 \\
0.9 & 0.8959 & 0.8000 & 0.7937 / 0.8064 & 0.3926 \\
\bottomrule
\end{tabular}
\end{table}

\paragraph{Negative-window truncation ablation ($H=50$ vs.\ full failed trajectories).}
We compare local negative start windows $[t_b, \min(t_b+H, t_{\mathrm{end}}))$ ($H=50$) against full failed suffixes $[t_b, t_{\mathrm{end}})$ in a four-arm controlled ablation on \emph{Beat Block Hammer} (\Cref{tab:fullneg-ablation}). All arms run at $p_{\mathrm{teleop}}=25\%$ with 6,704 positive frames, 69 failed episodes, and shared normalization (HG-DAgger = 64.0\%). Extending failures to full length expands the negative pool $3.9\times$ (3,243 to 12,638 valid start frames, with 74.3\% drawn from late tails beyond $t_b+50$). Three findings emerge.
(1) \emph{Late-tail corruption of $\mathbf v_-$:} matching the negative sampling share to local $H=50$ (32.6\%) preserves $\beta=1.0$ identically (84.0\% vs.\ 84.0\%, $p=1.000$). Yet enabling CFG ($\beta=2.0$) drops mass-matched full-length success to 71.5\% (62.0\% at $\beta=3.0$) against 86.0\% for local $H=50$ (+14.5pp, $p=4.22\times10^{-4}$). Late hesitation tails thus corrupt the negative contrast direction, explaining why $r=-$ stability requires $H=50$ window truncation.
(2) \emph{Sampling-share effect:} uniform sampling over full-length failures (65.3\% negative share) yields $\beta=1.0$ of 80.0\% at 3k and 81.5\% at step-aligned 4k. At 4k, $\beta=2.0$ likewise drops to 71.5\%.
(3) \emph{Velocity vs.\ action-space guidance:} completed-chunk action-space guidance on the same full-length 3k checkpoint matches velocity CFG across scales (80.0\% vs.\ 80.5\% at $\beta=2.0$, $p=1.000$). Local window truncation around $t_b$ is thus critical for reliable test-time CFG steering.

\begin{table}[t]
\centering\scriptsize
\setlength{\tabcolsep}{2.0pt}
\caption{Four-arm negative-window truncation ablation on \emph{Beat Block Hammer} ($p_{\mathrm{teleop}}=25\%$, 200 held-out scenes, $r=-$, HG-DAgger = 64.0\%). The indented row below full-neg uniform reports its step-aligned 4k checkpoint matching local $H=50$ and mass-matched.}
\label{tab:fullneg-ablation}
\begin{tabular}{@{}lcccccc@{}}
\toprule
Variant (step, neg \%) & 1.0 & 1.5 & \textbf{2.0} & 2.5 & 3.0 & Best \\
\midrule
Local $H=50$ (4k, 32.6\%) & \textbf{84.0} & 81.0 & \textbf{86.0} & \textbf{80.5} & \textbf{81.0} & \textbf{86.0} \\
Full-neg unif. (3k, 65.3\%) & 80.0 & 81.0 & 80.5 & 77.0 & 76.0 & 81.0 \\
\quad (same, step-aligned 4k) & 81.5 & 77.0 & 71.5 & 66.0 & 67.5 & 81.5 \\
Full-neg matched (4k, 32.6\%) & \textbf{84.0} & \textbf{83.0} & 71.5 & 70.0 & 62.0 & 84.0 \\
Full-neg + action (3k, 65.3\%) & 78.5 & 80.5 & 80.0 & 80.0 & 74.0 & 80.5 \\
\bottomrule
\end{tabular}
\end{table}

\paragraph{Branch-point ($t_b$) jitter and zero-$t_b$ robustness ablation.}
To test sensitivity to human annotation noise and whether $t_b$ can be omitted, we retrain \method{} ($p_{\mathrm{teleop}}=25\%$, 100\% neg) on multi-stage \emph{Place Can Basket} (6k steps) and short single-stage \emph{Beat Block Hammer} (4k steps). We compare exact $t_b$ against uniform jitter ($\pm 15$ and $\pm 30$ frames) and zero-$t_b$ full failed trajectories $[0, t_{\mathrm{end}})$ (\Cref{tab:tb-robustness}). Jittered branch points $\tilde t_b$ are clamped inside valid episode bounds and perturb only negative windows, keeping the 25\% expert corrections fixed (sampled uniformly). On multi-stage \emph{Place Can Basket}, $\pm 15$-frame jitter holds close to exact $t_b$ (79.0\% vs.\ 82.5\%, $p=0.360$; CFG lift +4.0pp). Larger $\pm 30$-frame jitter drops $-$8.0pp ($p=0.0328$), and removing $t_b$ via $[0, t_{\mathrm{end}})$ drops $-$10.0pp (72.5\% vs.\ 82.5\%, $p=0.0091$) while eliminating CFG lift (+8.0pp, $p=0.029$, to +0.0pp). Labeling valid pre-$t_b$ prefixes as negative corrupts the contrastive boundary. On short single-stage \emph{Beat Block Hammer}, $\pm 15$-frame jitter holds (90.5\% vs.\ 86.0\%, $p=0.176$; CFG lift +5.5pp), and $\pm 30$-frame jitter remains close (85.0\%, $p=0.888$). Removing $t_b$ on this task reaches 89.5\% via $\beta=1.0$ outcome conditioning (88.5\%, CFG lift +1.0pp, $p=0.845$) because failed attempts diverge near the start. This reconciles \emph{Beat Block Hammer} across~\Cref{tab:fullneg-ablation,tab:tb-robustness}. Including valid early frames in $[0, t_{\mathrm{end}})$ dilutes the negative contrast so CFG barely moves the policy (+1.0pp). By contrast, $[t_b, t_{\mathrm{end}})$ in~\Cref{tab:fullneg-ablation} concentrates late hesitation tails into $\mathbf v_-$ and degrades guided accuracy at $\beta=2.0$ (84.0\%$\to$71.5\% within the mass-matched arm, and 86.0\%$\to$71.5\% vs.\ local $H=50$).

\begin{table}[t]
\centering\scriptsize
\setlength{\tabcolsep}{1.6pt}
\caption{Branch-point ($t_b$) noise and zero-$t_b$ ablation ($p_{\mathrm{teleop}}=25\%$, 100\% neg, step-matched, 200 scenes/task). Exact paired McNemar tests report CFG lift ($\beta=1\to 2$) and $\Delta$ vs.\ exact $t_b$ at $\beta=2.0$.}
\label{tab:tb-robustness}
\begin{tabular}{@{}lcccc@{}}
\toprule
Task / Protocol & $\beta=1.0$ & $\beta=2.0$ & CFG lift ($p$) & $\Delta$ vs.\ exact ($p$) \\
\midrule
\emph{Place Can Basket} (6k) & & & & \\
Exact $[t_b, t_b+50)$ & 74.5 & \textbf{82.5} & +8.0 (0.029) & -- \\
Jitter $t_b \pm 15$ frames & 75.0 & 79.0 & +4.0 (0.268) & $-$3.5 (0.360) \\
Jitter $t_b \pm 30$ frames & 76.5 & 74.5 & $-$2.0 (0.689) & $-$8.0 (0.0328) \\
Zero-$t_b$ $[0, t_{\mathrm{end}})$ & 72.5 & 72.5 & +0.0 (1.000) & $-$10.0 (0.0091) \\
\midrule
\emph{Beat Block Hammer} (4k) & & & & \\
Exact $[t_b, t_b+50)$ & 84.0 & 86.0 & +2.0 (0.636) & -- \\
Jitter $t_b \pm 15$ frames & 85.0 & \textbf{90.5} & +5.5 (0.090) & +4.5 (0.176) \\
Jitter $t_b \pm 30$ frames & 79.5 & 85.0 & +5.5 (0.135) & $-$1.0 (0.888) \\
Zero-$t_b$ $[0, t_{\mathrm{end}})$ & 88.5 & 89.5 & +1.0 (0.845) & +3.5 (0.311) \\
\bottomrule
\end{tabular}
\end{table}

% !TeX root = ../main.tex
\section{Task criteria and real-world scoring}
\label{app:task-evaluation}
The seven simulation tasks are listed in~\Cref{tab:sim-results}, with evaluation seeds, paired McNemar testing, and offline diagnostics detailed in~\Cref{app:sim-evaluation}. The following criteria govern the three physical dual-arm tasks (\Cref{tab:real-results}), evaluated over 10 trials per policy and task.

\paragraph{Binary success.}
Block placement requires all five blocks to be inserted into their target slots. Ethernet insertion succeeds when the connector is physically seated in the port. Cup stacking succeeds when all five cups are stacked together upside down.

\paragraph{Progress scores.}
Each completed sub-stage awards one point independently of binary success. Ethernet insertion has three stages: grasping the cable, handing it to the second gripper, and inserting the plug. Cup stacking has five stages: four sequential merges into one tower, followed by a downward alignment press. Block placement awards one point per correctly inserted block in target order (five total). Maximum totals across 10 trials are 30, 50, and 50 points (3, 5, and 5 per trial).

A stage receives no point if its execution leaves an invalid configuration that causes the subsequent stage to fail. For cup stacking, an improper grasp incurs a single one-point deduction per trial even if the stack is completed, and repeated improper grasps within the same trial do not increase this deduction. Ethernet insertion and block placement have no grasp deduction.

\paragraph{Aggregation.}
Success rates are averaged equally across tasks within each domain. For the normalized physical progress score, each task total is divided by its maximum and the three fractions are averaged. Binary success and progress scores are reported separately.

\end{document}